\documentclass[11pt]{article} % For LaTeX2e
\usepackage[margin=1in]{geometry}
\usepackage{times}
\usepackage[numbers,square,sort&compress]{natbib}
\usepackage{xcolor}
\usepackage{amsmath,amsfonts,bm}

\def\eqref#1{equation~\ref{#1}}
\def\1{\bm{1}}

\DeclareMathAlphabet{\mathsfit}{\encodingdefault}{\sfdefault}{m}{sl}
\SetMathAlphabet{\mathsfit}{bold}{\encodingdefault}{\sfdefault}{bx}{n}

\usepackage{hyperref}
\usepackage{url}
\usepackage{graphicx}
\usepackage{booktabs}
\usepackage{algorithm}
\usepackage{algpseudocode}
\usepackage{caption}
\usepackage{subcaption}
\usepackage{enumitem}
\usepackage{amssymb}

\title{Multiple Shooting for Gradient-Based Planning with World Models}

\author{
Oumayma Bounou\thanks{Corresponding author: \texttt{ob2184@nyu.edu}} \\
NYU
\and
Yann LeCun \\
NYU, AMI Labs
}
\date{}

\newif\ifarxiv
\arxivtrue
\begin{document}

\maketitle

\begin{abstract}
Planning with world models is typically framed as a trajectory optimization problem where the goal is to find an action sequence that 
drives a system from an initial to a target state. Since world models are trained purely for prediction, the task-specific objective is specified only at inference, making the planner a key determinant of success.
Standard approaches formulate this as a single shooting problem, where actions are the only optimization variables and the objective is evaluated by unrolling a learned latent dynamics model.
However, optimizing through these rollouts compounds model errors, exposes the optimizer to many local minima, and is inherently sequential.
Multiple shooting formulations sidestep these issues by treating states as additional optimization variables but traditionally rely on second-order methods that scale poorly to high-dimensional latent spaces. 
We propose PALM, a first-order multiple shooting planner for learned latent spaces.
PALM treats latent states as explicit optimization variables and enforces dynamics consistency through an augmented Lagrangian. By relaxing dynamics constraints during optimization, PALM can move through infeasible regions and find better solutions on tasks where single shooting methods stall.
We evaluate PALM on navigation (Wall, PointMaze) and manipulation (PushT) tasks.
On Wall and PointMaze, PALM outperforms gradient-based baselines on average and degrades more slowly as the goal gets further: on the longest Wall crossing tasks, it succeeds on $82\%$ of tasks, against at most $31\%$ for other gradient-based planners. CEM achieves higher final success, but PALM reaches competitive success in less wall-clock time. On PushT, all planners reach similar success rates.

\end{abstract}

\section{Introduction}
\label{sec:intro}

\begin{figure}[h]
    \centering
    \includegraphics[width=\linewidth]{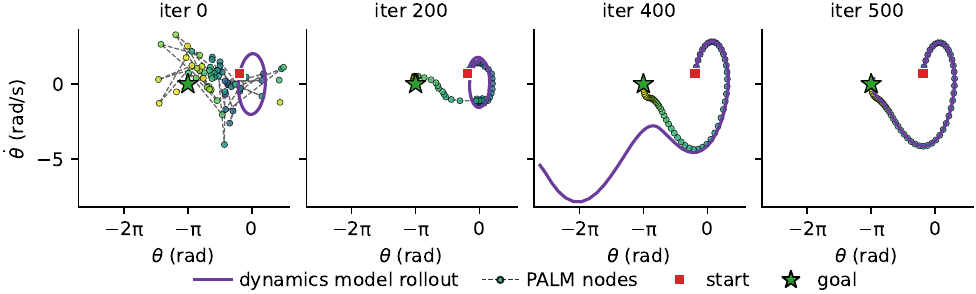}
    \caption{
        PALM on a pendulum swing-up with known dynamics in the $(\theta, \dot\theta)$ plane.
        Points are the shooting nodes, colored by timestep; the purple line is the rollout of the current actions from the start state (\textcolor{red}{$\blacksquare$}).
        PALM relaxes the dynamics constraints early in the optimization, so the nodes reach the goal (iteration $200$) before the rollout of the actions does.
        As the penalties and multipliers grow, the rollout of the actions converges to the nodes: the dynamics constraints are satisfied (iteration $500$).
        Appendix~\ref{app:pendulum} gives the setup; Figure~\ref{fig:wall_plan} shows the same behavior with a learned world model.}
    \label{fig:pendulum}
\end{figure}

% Why world models, planner is very important 
Learning predictive models of dynamical systems directly from sensory data is a central challenge in robotics and reinforcement learning. World models~\citep{ha2018world, hafner2019planet} address this by jointly learning an encoder to map high-dimensional observations onto compact latent features~\citep{lecun2022path}, 
and a predictor that models the dynamics of these features, conditioned on control inputs (which may themselves be encoded). These models can be rolled out without executing actions in the real world and thus allow planners to optimize trajectories entirely in latent space, offering a promising path toward data-efficient planning.
Trained on a predictive objective alone, without any task-specific reward, world models frame planning as an inference-time trajectory optimization problem: given initial and target embeddings of observations, the planner must find an action sequence that drives one to the other. 
Because the task is specified only at inference, a single world model can be used for arbitrary downstream tasks; but for the same reason, the quality of the planner directly determines what the world model can accomplish.

% How is planning with WM currently done and issues
Existing methods formulate planning as a single shooting problem where actions are the only decision variables, and the objective, a terminal cost on the latent reached by rolling out the predictor over a horizon $T$, is minimized.
This formulation, however, suffers from several limitations. First, prediction errors compound along the horizon: because the predictor is learned, each prediction is imperfect, and the autoregressive rollout feeds those errors back into the predictor.
Second, the resulting objective is non-convex with potentially many local minima. 
Third, the rollout is inherently sequential: latent states must be computed step by step, which prevents parallelization across timesteps within a candidate trajectory.

Sampling-based planners, such as the cross-entropy method (CEM)~\citep{rubinstein2004cross} and model predictive path integral (MPPI) control~\citep{williams2017model}, mitigate the non-convexity of the objective with a population of candidates, but every candidate is evaluated with an autoregressive rollout, so prediction errors still compound, and evaluating a population at every step is expensive. Gradient-based planners are a natural choice for differentiable world models and avoid the cost of evaluating on a population, but in the single shooting formulation, gradients with respect to early actions must propagate through $T$ Jacobian-vector products of the predictor, which may lead to vanishing or exploding gradients at long horizons.
Multiple shooting offers a principled alternative. Rather than optimizing over actions alone and obtaining the states from an autoregressive rollout, it optimizes over both states and actions and enforces the dynamics as constraints. When every time step is a shooting node, as in this work, multiple shooting and collocation are equivalent~\citep{betts2010practical, kelly2017introduction}.
Because each constraint depends only on adjacent states and a single action, the rollout limitations are addressed by design: the predictor is only called one step ahead, so prediction errors do not compound during optimization; gradients no longer propagate through $T$ compositions of the predictor; and the constraints at each step can be evaluated in parallel. While it has been the dominant approach to trajectory optimization in optimal control for decades~\cite{bock1984multiple, betts2010practical}, the resulting constrained problem is typically solved by second-order methods that scale cubically in the state dimension~\citep{wachter2006implementation, tassa2014control}. So far, multiple shooting has been applied to learned latent dynamics either with second-order solvers with specialized preconditioning~\citep{rybkin2020modellatco}, which remain limited to latent spaces of a few hundred dimensions, or with penalty methods~\citep{psenka2026grasp}, which need several auxiliary heuristics (state noise, stop-gradients, periodic serial rollouts) to handle the resulting optimization landscape.

In this work, we formulate planning in learned latent spaces as a multiple shooting problem  and solve it with PALM (Planning with Augmented-Lagrangian Multiple shooting), a first-order instantiation of the classical method of multipliers~\citep{hestenes1969multiplier, powell1969method} tailored to learned latent dynamics. PALM only requires a differentiable one-step dynamics function and handles latent states that combine multiple modalities.
Our contributions are:
\begin{itemize}[leftmargin=*, itemsep=2pt, topsep=2pt]
    \item We formulate planning in learned latent spaces as a multiple shooting problem and propose PALM, a first-order augmented Lagrangian solver that treats latent states as additional optimization variables alongside actions and enforces dynamics consistency through per-timestep multipliers and adaptive penalty coefficients, requiring only first order steps on the inner subproblem.
    \item We show that the combination of the augmented search space and the dynamics relaxation lets the optimizer move through infeasible regions of the joint state--action space and find better solutions on instances where single shooting methods stall. Multiplier updates then progressively tighten the constraint violations, returning a dynamically feasible trajectory at convergence.    
    \item We evaluate PALM on three environments (PushT, PointMaze, Wall) on tasks of increasing difficulty. On Wall and PointMaze, PALM achieves higher success rates than gradient-based planners. CEM achieves higher final success on the most challenging tasks, but PALM reaches comparable success in less wall-clock planning time. On PushT, all planners achieve similar success rates.
\end{itemize}

\section{Related work}
\paragraph{Model-based RL.}
Model-based RL methods learn dynamics models and use them for policy search or trajectory optimization, such as PILCO~\citep{deisenroth2011pilco}, guided policy search~\citep{levine2013guided}, and MPC with neural network dynamics~\citep{nagabandi2018neural}. From pixel observations, Embed to Control (E2C)~\citep{watter2015embed} learns locally linear latent dynamics and uses iLQR to plan in the learned latent space. Other methods learn dynamics from pixels and plan using LQR~\citep{zhang2019solar}, trajectory optimization~\citep{finn2016deep}, or sampling-based planning~\citep{finn2017deep}. These methods either learn a policy, restrict the model (locally linear dynamics, low-dimensional latents), or plan using single shooting. In contrast, PALM, which we introduce in Section~\ref{sec:palm}, can be applied at inference with any differentiable predictor with high-dimensional latents, and treats latent states as optimization variables.

\paragraph{Planning with learned world models.}
Closer to our setting, a long line of work learns latent dynamics from high-dimensional observations and uses them to plan. World Models~\citep{ha2018world}, PlaNet~\citep{hafner2019planet}, and the Dreamer family~\citep{hafner2020dreamer, hafner2021mastering, hafner2025mastering} learn reconstruction-based latent dynamics. TD-MPC~\citep{hansen2022tdmpc} and TD-MPC2~\citep{hansen2024tdmpc2} drop reconstruction, instead learning deterministic latent models with a self-consistency objective and coupling them with online planning. Methods that train a task-specific policy on top of the world model~\citep{hafner2020dreamer, hafner2021mastering} must be retrained for each new objective. A promising recent line builds latent
dynamics on top of joint-embedding predictive architectures
(JEPAs)~\citep{lecun2022path, assran2023self, bardes2024revisiting, assran2025vjepa2},
training entirely on a predictive objective with no reward signal or goal
conditioning, so that the task is specified only at inference through the
planner. DINO-WM~\citep{zhou2025dinowm} builds a predictor on frozen DINOv2 patch tokens and evaluates planning on PushT, PointMaze, and Wall, following the reward-free setup of~\citet{sobal2025learning}, while
LeWorldModel~\citep{maes2026lewm} trains a JEPA end-to-end from pixels into a compact latent. We use the same environments and offline data, and build our own evaluation sets. The JEPA-based models we build on avoid retraining by specifying the task only at inference, allowing a single world model to serve arbitrary goals. The resulting trajectory optimization problem is solved by a planner. PALM is one such planner and is in principle compatible with any of these architectures.

\paragraph{Single-shooting planners.}
Existing planners nearly all adopt a single shooting formulation: actions are the only optimization variables, and the latent trajectory is obtained by autoregressive rollout of the predictor. Sampling-based methods are widely used: CEM~\citep{rubinstein2004cross}, MPPI~\citep{williams2017model} and variants such as iCEM~\citep{pinneri2020icem}
mitigate the non-convex landscape with a population of candidates and are the planners of choice in~\citet{chua2018pets, hafner2019planet, hansen2024tdmpc2, maes2026lewm}. Gradient-based alternatives (Universal Planning Networks~\citep{srinivas2018upn},
Grad-CEM~\citep{bharadhwaj2020model}) exploit the differentiability of the predictor but must propagate gradients through $T$
Jacobian-vector products, which may become unstable at long horizons. Compounding prediction error has historically been managed at the cost of expressiveness, through short planning horizons~\citep{chua2018pets, ebert2018visual} or model ensembles~\citep{janner2019mbpo}. A complementary line of work addresses the problem from the \emph{model} side, smoothing the planning landscape via curvature regularization~\citep{wang2026temporal_straightening} or
adversarial finetuning~\citep{parthasarathy2025closing}. Our contribution is orthogonal: we change the optimization \emph{formulation} so that compounding does not arise in the inner loop in the first place, and PALM can in principle be combined with any of these model-side improvements.

\paragraph{Multiple shooting, collocation, and augmented Lagrangians.}
Multiple shooting~\citep{bock1984multiple} and direct
collocation~\citep{hargraves1987direct, betts2010practical, becerra2012practical, kelly2017introduction} are standard approaches to
trajectory optimization in classical optimal control: states are treated as optimization variables alongside actions, and dynamics are imposed as equality
constraints. The resulting nonlinear programs are typically solved with second-order methods such as sequential quadratic programming, interior point methods~\citep{wachter2006implementation}, or differential dynamic programming~\citep{mayne1966second, mayne1973differential, tassa2014control}. These solvers exploit the banded structure of the KKT system to achieve $\mathcal{O}(T \cdot d^3)$ per-iteration cost, but remain prohibitive when the state dimension $d$ is large, as it is for modern world models. Augmented Lagrangian methods~\citep{hestenes1969multiplier, powell1969method, bertsekas2014constrained, Boydetal2010} decouple the constrained problem into subproblems amenable to first-order solvers, avoiding the need for Hessian factorizations. Their key advantage over pure penalty methods~\citep{nocedal2006numerical} is that the multiplier updates drive constraint violations to zero with a bounded penalty coefficient~\citep{bertsekas2014constrained}, keeping the inner subproblem well-conditioned. Augmented Lagrangian formulations have been used in adjacent settings, including large-scale PDE-constrained control~\citep{fang2022parallel}, multiple-shooting Neural ODE training~\citep{turan2021multiple, prabhu2025condensing}, and neural network training viewed as optimal control~\citep{evens2021neural}, which also makes the connection to target propagation~\citep{lee2015difference} explicit. To our knowledge, however, first-order augmented Lagrangian methods have not been applied to inference-time planning in learned latent spaces.

\paragraph{State-space planning with learned dynamics.}
Latent-Space Collocation~\citep[LatCo;][]{rybkin2020modellatco} is the closest precedent: it optimizes latent states and actions and enforces dynamics through a Lagrangian, maximizing a learned reward.
PALM differs in two aspects.
First, LatCo constrains the squared norm of the dynamics residual, with one scalar multiplier per timestep, whereas PALM constrains the residual itself, with one multiplier per latent dimension per timestep.
Second, LatCo takes damped Gauss--Newton steps, whose cost grows cubically with the latent dimension when the linear system is solved directly, whereas PALM solves its augmented Lagrangian subproblem with a first-order method.
GRASP~\citep{psenka2026grasp} also optimizes latent states, but enforces dynamics with a quadratic penalty and adds three mechanisms to handle the resulting landscape: noise on the states, stop-gradients on the state inputs of the predictor, and periodic single shooting refinements of the actions.
We find that the augmented Lagrangian formulation alone achieves better performance on the same tasks (Sec.~\ref{sec:experiments}, Table~\ref{tab:success_rates}).

\section{Method}
We formulate planning in learned latent spaces as a multiple shooting problem and solve it with a first-order augmented Lagrangian method. This section introduces the problem (Sec.~\ref{sec:formulation}), presents the multiple shooting reformulation (Sec.~\ref{sec:ms-formulation}), and describes the PALM algorithm (Sec.~\ref{sec:palm}).

\subsection{Problem formulation}
\label{sec:formulation}
Let $\mathcal{Z}\subset \mathbb{R}^n$ be a state space,
$\mathcal{U} \subset \mathbb{R}^d$ an action space, and
$f: \mathcal{Z} \times \mathcal{U} \to \mathcal{Z}$ a differentiable
dynamics function such that $z_{t+1} = f(z_t, u_t)$.
Given an initial state $z_0$ and a goal state $z_g$, we seek a
sequence of $T$ actions $\boldsymbol{u}=[u_0, \dots, u_{T-1}]$ that brings $f^{[T]}(z_0, \boldsymbol{u})$ close to $z_g$, where $f^{[T]}$ denotes applying $f$ autoregressively $T$ times starting from $z_0$.
In the world model setting we consider, $\mathcal{Z}$ is the latent space of a learned encoder $\Phi$ that maps observations to latent states, $f$ is a learned predictor, and initial and goal states are encoded from observations as $z_0 = \Phi(o_0)$ and $z_g = \Phi(o_g)$. Reaching $z_g$ in latent space serves as a proxy for bringing the system to the state observed in $o_g$.

\paragraph{Single shooting.}
Mathematically, the problem can be formalized as 
\begin{equation}
    \label{eq:ss_objective}
    \min_{\boldsymbol{u}} \;\|f^{[T]}(z_0, \boldsymbol{u}) - z_g\|_2^2 + \frac{\alpha_u}{Td} \sum_{t=0}^{T-1}\|u_t\|_2^2,
\end{equation}
where the only optimization variables are the actions $\boldsymbol{u}$ and $\alpha_u \geq 0$ weights the action regularization. As discussed in Section~\ref{sec:intro}, this formulation compounds prediction errors along the horizon, requires gradient propagation through $T$ compositions of $f$, and prevents parallelization across timesteps.

\subsection{Multiple shooting formulation}
\label{sec:ms-formulation}
We reformulate problem~\ref{eq:ss_objective} by introducing the intermediate latent states $\boldsymbol{z}=[z_1, \dots, z_{T-1}]$ as additional optimization variables and imposing the dynamics as explicit constraints:
\begin{equation}
\label{eq:ms_objective}
\min_{\boldsymbol{u}, \boldsymbol{z}}\;
\frac{\alpha_g}{2}\|z_g-f(z_{T-1},u_{T-1})\|_2^2
+\frac{\alpha_u}{Td}\sum_{t=0}^{T-1}\|u_t\|_2^2
\;\;\text{s.t.}\;\;
z_{t+1}=f(z_t,u_t),\quad
u_t\in\mathcal{U},
\end{equation}
where $\alpha_g > 0$ and $\alpha_u \geq 0$ weight the goal term and the action regularization, and $\mathcal{U}$ is the set of admissible actions. The dynamics constraints hold for $t = 0, \dots, T-2$ and the action constraints for $t = 0, \dots, T-1$. The terminal condition $z_g = f(z_{T-1}, u_{T-1})$ appears as a quadratic penalty in the objective, and the action bounds are enforced by projection after each optimization step.
At optimality, problems~\ref{eq:ss_objective} and~\ref{eq:ms_objective} are equivalent, but solving problem~\ref{eq:ms_objective} addresses the three limitations of problem~\ref{eq:ss_objective}: each constraint calls $f$ only one step ahead, so errors do not compound during optimization, gradients no longer propagate through $T$ compositions of $f$, and all constraints can be evaluated in parallel.

\subsection{PALM: first-order augmented Lagrangian solver}
\label{sec:palm}
We solve the constrained problem~\ref{eq:ms_objective} using the method of multipliers~\citep{hestenes1969multiplier, powell1969method}. 
The formulation itself is standard~\citep{bertsekas2014constrained, nocedal2006numerical}; our contribution is showing that it can be applied directly to learned latent dynamics with a first-order inner solver. 
Defining the dynamics residual $c_t = z_{t+1} - f(z_t, u_t)$ for $t = 0, \dots, T{-}2$, the augmented Lagrangian of the problem is
\begin{equation}
\label{eq:ms_al}
\begin{aligned}
    \mathcal{L}(\boldsymbol{u}, \boldsymbol{z}, \boldsymbol{\lambda}) & = \frac{\alpha_g}{2}\|z_g - f(z_{T-1}, u_{T-1})\|_2^2 + \frac{\alpha_u}{Td} 
     \sum_{t=0}^{T-1} \|u_t\|_2^2
    + \sum_{t=0}^{T-2} \lambda_t^\top c_t
    + \sum_{t=0}^{T-2}\frac{\rho_t}{2} \|c_t\|_2^2,
\end{aligned}
\end{equation}
where $\lambda_t \in \mathbb{R}^n$ is the Lagrange multiplier for constraint $c_t$ and $\rho_t > 0$ is its penalty coefficient. We use per-timestep penalties $\boldsymbol{\rho} = [\rho_0, \dots, \rho_{T-2}]$ because constraint violations at different timesteps can differ in scale. 
When the latent state concatenates multiple modalities, we write $z_t^m$ for the features of modality $m$ in $z_t$ and define one residual per modality, $c_t^m = S_m\bigl(z_{t+1}^m - f(z_t, u_t)^m\bigr)$, with its own multiplier $\lambda_t^m$ and penalty $\rho_t^m$, where $S_m$ is a scaling matrix. The goal term is scaled the same way (Appendix~\ref{app:impl-palm}). 
The augmented Lagrangian combines the advantages of penalty methods and Lagrangian duality: the quadratic penalty makes the inner subproblem well-conditioned for first-order optimization, while the multiplier updates drive constraint violations to zero without requiring the penalty coefficients in $\boldsymbol{\rho}$ to grow unboundedly~\citep{bertsekas2014constrained}.

\paragraph{Primal--dual algorithm.}
PALM alternates between a \emph{primal step} (inner loop), which minimizes Eq.~\ref{eq:ms_al} over $(\boldsymbol{z}, \boldsymbol{u})$ with $\boldsymbol{\lambda}$ fixed, and a \emph{dual step} (outer loop), which updates the multipliers and penalty coefficients. The primal step runs $K$ iterations of Adam~\citep{kingma2014adam} on $\mathcal{L}$. 
We do not solve the primal step to convergence: the method of multipliers allows inexact minimization of the augmented Lagrangian~\citep{bertsekas2014constrained}, and we use a small fixed number of inner steps $K$.
Figure~\ref{fig:palm_optimization} shows the dynamics residual during optimization. 

\paragraph{Outer-loop schedule.}
\label{sec:method-outer-loop}
We adopt the adaptive penalty and multiplier schedule of Algorithm~17.4 in~\citet{nocedal2006numerical}. After each primal step, we evaluate the dynamics residuals and update each timestep and modality independently. 
We compare the
squared residual $\|c_t^m\|_2^2$ with its tolerance $\tau_t^m$. When the residual is above its tolerance and the penalty is below
its cap, we increase $\rho_t^m$ and skip the multiplier update.
Otherwise, if the residual is above the tolerance floor $\tau_{\min}^m$, we update the multiplier
\begin{equation}
    \lambda_t^m \leftarrow
    \lambda_t^m+\eta\rho_t^m c_t^m.
\end{equation}
Finally, we update the tolerance: if the residual is within tolerance, we tighten it to $\beta_-\tau_t^m$; otherwise, we loosen it to $\beta_+\tau_t^m$. The tolerance never goes below the floor $\tau_{\min}^m$.
The terminal weight $\alpha_g$ stays fixed. 
\ifarxiv
Hyperparameter values are given in Appendix~\ref{app:impl-palm}.
\else
The full procedure (Algorithm~\ref{algo:PALM}) and hyperparameter values are given in Appendix~\ref{app:impl-palm}.
\fi

\paragraph{Stopping criterion.}
The algorithm stops when all intermediate tolerances reach their floors, \mbox{$\tau_t^m = \tau_{\min}^m$} for all $t \leq T-2$ and all modalities $m$, or when $\max_{0 \leq t \leq T-1} \sum_{m} \|c_t^m\|_2^2 < \tau_{\mathrm{conv}}$, where $c_{T-1}^m$ is the terminal residual. Otherwise, it stops after $K_{\max}$ outer iterations.

\ifarxiv
\begin{algorithm}[h]
\caption{PALM}
\label{algo:PALM}
\begin{algorithmic}[1]
\Require initial latent $z_0$, goal latent $z_g$, predictor $f$,
horizon $T$, inner-step count $K$, maximum outer iterations
$K_{\max}$

\State Initialize $\boldsymbol{u}$ with Gaussian noise and
$\boldsymbol{z}=[z_1,\ldots,z_{T-1}]$ by perturbed interpolation
between $z_0$ and $z_g$
\State Initialize $\lambda_t^m \leftarrow 0$, $\rho_t^m \leftarrow \rho_{\mathrm{init}}$ for $t=0,\ldots,T-2$ and all $m$
\For{$k=0,\ldots,K_{\max}-1$}
    \State Run $K$ Adam steps on $\mathcal{L}$ over
    $(\boldsymbol{z},\boldsymbol{u})$, clipping actions to their
    bounds after each step
    \State Update the learning rates according to their schedule

    \If{$k=K_{\max}-1$}
        \State \Return $\boldsymbol{u}$
    \EndIf

    \State Compute
    $c_t^m \leftarrow S_m\bigl(z_{t+1}^m-f(z_t,u_t)^m\bigr)$
    for $t=0,\ldots,T-2$ and all $m$
    \State Compute the terminal residual
    $c_{T-1}^m \leftarrow
    S_m\bigl(z_g^m-f(z_{T-1},u_{T-1})^m\bigr)$
    for all $m$

    \If{$k=0$}
        \State $\tau_t^m \leftarrow
        \max(r\|c_t^m\|_2^2,\tau_{\min}^m)$
        for $t=0,\ldots,T-2$ and all $m$
        \Comment{calibrate tolerances}
    \EndIf

    \For{each $t=0,\ldots,T-2$ and all $m$}
        \If{$\|c_t^m\|_2^2>\tau_t^m$
            and $\rho_t^m<\rho_{\mathrm{limit}}$}
            \State $\rho_t^m \leftarrow \gamma\rho_t^m$
        \ElsIf{$\|c_t^m\|_2^2\geq\tau_{\min}^m$}
            \State $\lambda_t^m \leftarrow
            \lambda_t^m+\eta\rho_t^m c_t^m$
        \EndIf

        \If{$\|c_t^m\|_2^2>\tau_t^m$}
            \State $\tau_t^m \leftarrow
            \max(\beta_+\tau_t^m,\tau_{\min}^m)$
        \Else
            \State $\tau_t^m \leftarrow
            \max(\beta_-\tau_t^m,\tau_{\min}^m)$
        \EndIf
    \EndFor

    \If{all intermediate tolerances are at their floors
        \textbf{or}
        $\max_{0\leq t<T}\sum_{m}\|c_t^m\|_2^2
        <\tau_{\mathrm{conv}}$}
        \State \Return $\boldsymbol{u}$
    \EndIf
\EndFor
\end{algorithmic}
\end{algorithm}

\fi

\section{Experiments}
\label{sec:experiments}
We evaluate PALM along three axes:
(1)~success rate compared with gradient-based and sampling-based planners, and how it changes with task difficulty
(Sec.~\ref{sec:results-main});
(2)~how PALM's goal loss and dynamics residual change during optimization, and how the dynamics relaxation helps it escape poor stationary points (Sec.~\ref{sec:understanding} and~\ref{sec:analysis-local-minima}); and (3)~success rate as a function of wall-clock planning time (Sec.~\ref{sec:results-efficiency}).

\subsection{Setup}
\paragraph{Environments.}
We evaluate PALM on three environments spanning navigation (Wall and PointMaze) and manipulation (PushT) (Appendix, Fig.~\ref{fig:envs}). \textbf{PointMaze} requires a point-mass agent to navigate from a start to a
goal location through a maze.
\textbf{Wall} requires the agent to reach a goal in one of two rooms separated by a wall with a door.
\textbf{PushT} requires the agent to push a T-shaped block to a target
pose. All three environments use $2$-dimensional continuous actions (Appendix~\ref{app:action-distribution}).

\paragraph{Evaluation sets.}
For each environment, we generate sets of start--goal pairs of increasing difficulty.
Each goal is the state reached by an expert trajectory $k$ environment steps after the start (details in Appendix~\ref{app:eval-sets}).
Unlike the protocol of prior world model papers~\citep{zhou2025dinowm, psenka2026grasp, maes2026lewm}, which samples goals $k$ steps ahead along non-optimal dataset trajectories, this makes $k$ a measure of task difficulty.
On Wall, tasks differ in whether the agent is on the same side of the wall in start and goal, or on a different side (the agent has to cross the door to reach the goal).
On PointMaze, the agent has to reach the goal either with a certain velocity (\emph{passthrough}) or with low velocity (\emph{rest}).
On PushT, tasks differ in how much the T translates and rotates between start and goal.
We use $k \in \{25, 30, 40, 50\}$ on Wall, $\{10, 15, 20, 25\}$ for PointMaze passthrough goals, $\{25, 30, 35, 40\}$ for rest goals, and $k=25$ on PushT, with $9$ translation--rotation sets (Appendix, Table~\ref{tab:eval-sets}).
All environments use a frameskip of $5$: each planned action concatenates $5$ environment actions, so a plan of $T$ actions covers $5T$ environment steps.

\paragraph{World model.}
For each environment, we train a world model on the offline
trajectories from DINO-WM~\citep{zhou2025dinowm}: 
a frozen DINOv2 backbone encodes observations into patch features, and we train a CNN projector that compresses them to a $14\!\times\!14\!\times\!8$ latent, jointly with a latent predictor that evolves the projected features conditioned on actions (Appendix~\ref{app:wm-architecture}). All planners share
the same trained world model per environment.

\paragraph{Baselines.}
We compare PALM against three single shooting and two multiple shooting planners.
\textbf{SS-Grad} optimizes actions alone with Adam on the single shooting objective (Eq.~\ref{eq:ss_objective}), with latent states obtained by autoregressive rollouts of $f$.
\textbf{CEM}~\citep{rubinstein2004cross} optimizes actions on the same single shooting objective by iteratively sampling and refitting a distribution over action sequences.
\textbf{MPPI}~\citep{williams2017model} optimizes actions on the same objective by iteratively sampling around the current mean and updating it with an exponentially weighted average of the best samples.
\textbf{LatCo}~\citep{rybkin2020modellatco} jointly optimizes latent states and actions under dynamics constraints and bounds on the actions. Like PALM, it alternates primal and dual steps, but its primal step is a single damped Gauss--Newton step on states and actions, and its dual step updates one scalar multiplier per timestep, applied to the squared dynamics residual.
\textbf{GRASP}~\citep{psenka2026grasp} is a pure penalty method: it lifts latent states as optimization variables and enforces dynamics using a quadratic penalty, without Lagrange multipliers. It combines this penalty with state-noise injection, state-input stop-gradients, and periodic single shooting gradient refinements of the actions.
All planners use the same trained world model, planning instances, and planning horizons.
We adapt LatCo and GRASP to our goal-reaching, open-loop setting (Appendix~\ref{app:impl-latco} and~\ref{app:impl-grasp}). In particular, the original GRASP protocol periodically executes intermediate plans in the simulator and reports an instance as successful if one of these executions succeeds. This uses simulator feedback that is unavailable in our setting, so we run GRASP for a fixed number of refinement phases and return its final actions.
Hyperparameters for all methods are in Table~\ref{tab:baseline-hparams}.

\paragraph{Evaluation protocol.}
Each method is evaluated on every set of Table~\ref{tab:eval-sets}.
The planner runs its full optimization loop; the resulting action sequence is executed in the simulator once, without replanning.
No planner uses the simulator during optimization. PALM stops when its stopping criterion is met (Section~\ref{sec:palm}) or after a maximum number of iterations; baselines run for a fixed budget.
We report success rate using the per-environment criteria of DINO-WM~\citep{zhou2025dinowm} on Wall and PointMaze; on PushT, success only requires the T-shaped block to reach its target pose (Appendix~\ref{app:sr-thresholds}).
We report the mean and standard deviation of the success rate over $3$ seeds, where a seed changes the planner initialization. For success rate against planning time (Figures~\ref{fig:sr_vs_time} and~\ref{fig:sr_vs_time_more}) and the PushT per-set results (Table~\ref{tab:pusht_sets}), we report the mean and standard deviation over $6$ groups of $50$ start--goal pairs of one seed. Wall-clock times are measured on one NVIDIA A100 and include only the planner's optimization.
PALM-specific optimization details are in Appendix~\ref{app:impl-palm}.

\subsection{Planning performance}
\label{sec:results-main}

\begin{figure}[h]
\centering
\includegraphics[width=\linewidth]{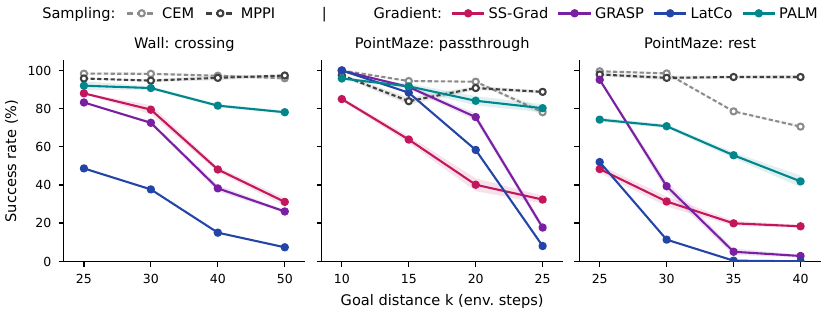}
\caption{Success rate as a function of the goal distance $k$ (environment steps), with planning horizon $T = k/5$. Wall crossing: start and goal are on opposite sides of the wall. PointMaze passthrough: the goal is a position and velocity reached by the expert. PointMaze rest: the goal is a position with near-zero velocity. Mean $\pm$ std over $3$ seeds, and LatCo uses one seed. Wall same-side tasks are in Appendix~\ref{app:more-results}.}
\label{fig:difficulty}
\end{figure}

Table~\ref{tab:success_rates} reports success rates on all evaluation sets, and Figure~\ref{fig:difficulty} shows success rate as a function of goal distance.
On navigation tasks, the differences between planners grow with task difficulty: all reach high success rates on easy tasks, while on harder tasks PALM keeps a high success rate and the success rate of the other gradient-based planners drops sharply.

\paragraph{On easy tasks, most planners succeed.}
On Wall same-side tasks, where the agent does not need to cross the wall through the door, CEM, MPPI, LatCo and PALM all exceed $98\%$ (Appendix~\ref{app:more-results}).
On the shortest PointMaze goals, GRASP and LatCo also succeed on almost all pairs ($99.9\%$ and $100\%$ on passthrough goals at $k=10$, and $95.1\%$ for GRASP on rest goals at $k=25$).

\paragraph{On harder tasks, PALM is more robust than other gradient-based planners.}
On Wall crossing tasks, where the agent must go through the door, and on PointMaze rest goals, where it must stop at the goal, PALM has a higher success rate than SS-Grad, GRASP and LatCo: $85.6\%$ against at most $61.7\%$ on Wall crossing tasks, and  $60.6\%$ against at most $35.6\%$ on PointMaze rest goals.
The gap grows with goal distance. The success rate of SS-Grad, GRASP and LatCo drops quickly with distance, while PALM's decreases much less: at $k=50$ on Wall crossing tasks, PALM succeeds on $78.1\%$ of the pairs, against $31.1\%$ for SS-Grad, $26.1\%$ for GRASP and $7.3\%$ for LatCo. Optimizing the states is therefore not sufficient on its own: GRASP and LatCo drop to $26\%$ or less at the largest distances. Unlike GRASP, PALM needs no state noise, stop-gradients or single shooting refinements to reach this performance.

\paragraph{On the hardest tasks, sampling-based planners remain the strongest.}
CEM has the highest success rate on Wall crossing tasks, and MPPI on PointMaze rest goals. PALM matches CEM on PointMaze passthrough goals and exceeds it at the largest distance ($80.2\%$ against $78.1\%$ at $k=25$).
CEM and MPPI evaluate a population of candidates at every iteration, while PALM optimizes a single trajectory per start--goal pair; as a result, PALM reaches high success rates earlier than CEM (Section~\ref{sec:results-efficiency}).

\paragraph{On PushT, most planners perform similarly.}
CEM, SS-Grad, GRASP and PALM reach between $37\%$ and $41\%$, and MPPI reaches $30.4\%$.
Results on each PushT set are in Appendix~\ref{app:more-results}.

\begin{table}[h]
\centering
\caption{Success rate (\%) of each planner. Each column averages the sets of Table~\ref{tab:eval-sets} for that task type. CEM and MPPI are sampling-based; the other planners are gradient-based. Bold: best gradient-based planner. Mean $\pm$ std over $3$ seeds. $^\dagger$One seed.}
\label{tab:success_rates}
\begin{tabular}{lccccc}
\toprule
& \multicolumn{2}{c}{Wall} & \multicolumn{2}{c}{PointMaze} & PushT \\
\cmidrule(lr){2-3} \cmidrule(lr){4-5} \cmidrule(lr){6-6}
Planner & same-side & crossing & passthrough & rest & all sets \\
\midrule
CEM     & $99.8 \pm 0.1$ & $97.4 \pm 0.1$ & $91.7 \pm 0.4$ & $86.8 \pm 0.4$ & $39.7 \pm 0.5$ \\
MPPI    & $99.3 \pm 0.1$ & $96.0 \pm 0.5$ & $90.2 \pm 1.0$ & $96.8 \pm 0.6$ & $30.4 \pm 0.2$ \\
\midrule
SS-Grad & $82.8 \pm 0.5$ & $61.7 \pm 0.8$ & $55.3 \pm 1.0$ & $29.5 \pm 0.9$ & $\mathbf{40.3 \pm 0.4}$ \\
GRASP   & $74.3 \pm 0.6$ & $55.0 \pm 0.4$ & $71.1 \pm 0.8$ & $35.6 \pm 1.3$ & $37.9 \pm 0.2$ \\
LatCo$^\dagger$ & $\mathbf{99.7}$ & $27.2$ & $63.7$ & $15.9$ & $28.8$ \\
PALM    & $98.6 \pm 0.3$ & $\mathbf{85.6 \pm 0.1}$ & $\mathbf{87.9 \pm 0.8}$ & $\mathbf{60.6 \pm 0.5}$ & $37.6 \pm 0.3$ \\
\bottomrule
\end{tabular}
\end{table}

\subsection{Understanding PALM's optimization}
\label{sec:understanding}
\subsubsection{Goal loss and dynamics consistency}
\begin{figure}[h]
    \centering
    \includegraphics[width=\linewidth]{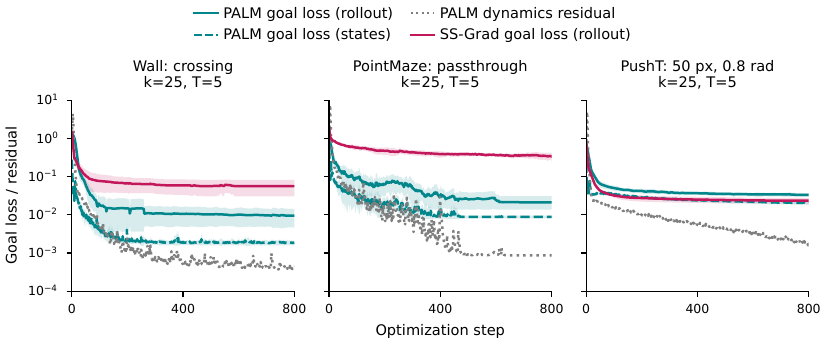}
    \caption{
        Goal loss and dynamics residual during optimization.
        We show PALM's goal loss evaluated on its optimized states and on a rollout of its actions, together with its
        mean squared dynamics residual. SS-Grad's forward-rollout goal loss is shown for comparison.
        All tasks use a planning horizon of $T=5$,
        corresponding to $k=25$ environment steps. Each set contains $284$ to $300$ start--goal pairs.
    }
    \label{fig:palm_optimization}
\end{figure}

Figure~\ref{fig:palm_optimization} shows how PALM's goal loss and dynamics residual evolve during optimization.
Early in the optimization, the goal loss on the optimized states decreases quickly while the dynamics residual is still large: the states move toward the goal without being consistent with the dynamics. As the penalty and the multipliers grow, the residual decreases, and the goal loss of the rollout of PALM's actions approaches the goal loss on its optimized states.
PALM ends with a lower rollout goal loss than SS-Grad on PointMaze ($0.021$ vs. $0.337$) and Wall ($0.0095$ vs. $0.056$); on PushT, SS-Grad ends lower ($0.024$ vs. $0.033$). Final residuals and stopping conditions are reported in Appendix~\ref{app:palm-residuals}.

\subsubsection{Qualitative analysis on Wall}
Figure~\ref{fig:wall_plan} shows how PALM and SS-Grad plans develop on one Wall crossing task ($k=50$, $T=10$) where PALM succeeds and SS-Grad fails. Appendix~\ref{app:pendulum} shows the same behavior on a pendulum swing-up with known dynamics.
A failure case of PALM is shown in Figure~\ref{fig:wall_plan_failure}, where the world model lets the plan pass through the wall.

\subsection{Analysis: escaping poor stationary points}
\label{sec:analysis-local-minima}
We investigate how the dynamics relaxation helps in escaping the poor stationary points that SS-Grad stops at.
For every start--goal pair, we record the final goal loss $\|f^{[T]}(z_0, \boldsymbol{u}) - z_g\|_2^2$ of the actions returned by PALM and SS-Grad.
Appendix Figure~\ref{fig:scatter-cost} plots one against the other.
On Wall, SS-Grad ends with a goal loss above $0.1$ while PALM ends below $0.1$ on $47.3\%$ of the pairs; the reverse happens on $3.3\%$, and both end above $0.1$ on $10.7\%$.
On PointMaze, these fractions are $54.7\%$, $1.0\%$ and $0.7\%$.
On these pairs, SS-Grad stops at actions with a high goal loss, while PALM, by optimizing the states jointly with the actions, finds actions with a lower goal loss. With the same objective and budget as PALM, SS-Grad still reaches worse stationary points (Appendix~\ref{app:ssgrad-same-objective}, Table~\ref{tab:ssgrad-same-objective}).
On PushT, PALM ends with a slightly higher goal loss than SS-Grad on most pairs (Appendix Figure~\ref{fig:scatter-cost-pusht}).

\subsection{Computational efficiency}
\label{sec:results-efficiency}
\begin{figure}[htbp]
\centering
\includegraphics[width=\linewidth]{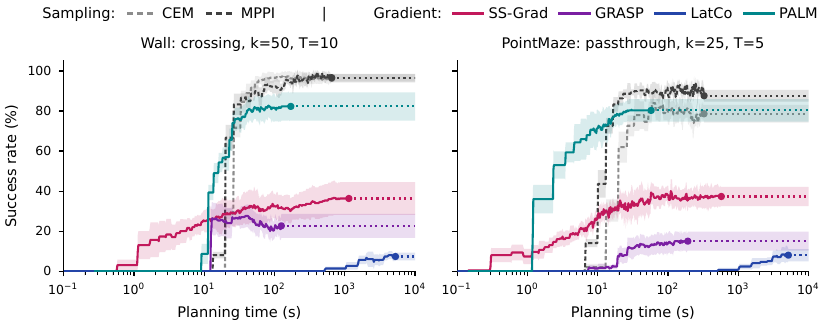}
\caption{Success rate as a function of wall-clock planning time, measured for a batch of $50$ start--goal pairs on one NVIDIA A100. LatCo solves the $50$ pairs one at a time. Mean $\pm$ std over $6$ groups of $50$ pairs. After a planner stops, its final success rate is held constant (dotted line). Results on PushT and PointMaze rest goals are in Appendix~\ref{app:more-results}.}
\label{fig:sr_vs_time}
\end{figure}

Figure~\ref{fig:sr_vs_time} shows success rate as a function of wall-clock planning time on Wall crossing tasks at $k=50$ and PointMaze passthrough goals at $k=25$.
The time counts only the planner's optimization, for a batch of $50$ start--goal pairs on one NVIDIA A100. 
%Times to reach a success rate are the mean over the $6$ groups of the first time each group reaches it.
%
PALM reaches high success rates earlier than CEM and MPPI.
On PointMaze passthrough goals, PALM reaches $70\%$ after $8.5$\,s, while CEM and MPPI need $30.7$\,s and $13.7$\,s.
On Wall crossing tasks, PALM reaches $50\%$ after $14.4$\,s, while CEM and MPPI need $26.3$\,s and $19.7$\,s. PALM and MPPI reach $70\%$ at about the same time ($24.5$\,s and $24.1$\,s), and CEM and MPPI then reach a higher final success rate.
The other gradient-based planners remain below $40\%$.
PALM stops when its stopping criterion is met, so its curve ends earlier; the baselines have no stopping criterion and run for a fixed number of iterations.
On PointMaze rest goals at $k=25$, PALM reaches $41.7\%$ at $2.1$\,s but ends below CEM, MPPI and GRASP. On PushT, all planners reach a similar final success rate and SS-Grad is the fastest (Appendix~\ref{app:more-results}).

\subsection{Sampling-based vs.\ gradient-based planners}
\label{sec:discussion}
Sampling-based planners explore the non-convex objective of Eq.~\ref{eq:ss_objective} more broadly. They reach the highest final success rate on Wall and PointMaze (Table~\ref{tab:success_rates}), with the largest gap on PointMaze rest goals. Their cost is the number of samples: each iteration requires one full rollout per sample. Gradient-based planners on the other hand have cheaper iterations: one backward pass gives a descent direction in all action dimensions, whereas the number of samples a sampling-based planner needs grows with the action dimension. Gradient-based planners are local and follow the gradients of the model, so they can converge to poor stationary points (Section~\ref{sec:analysis-local-minima} and Appendix~\ref{app:ssgrad-same-objective}). PALM reduces this effect but does not remove it.
PALM reaches a $50\%$ success rate much faster than sampling-based planners on Wall crossing tasks and PointMaze passthrough goals (Section~\ref{sec:results-efficiency}). This matters especially in closed-loop MPC, a common setting in robotics: each replanning step is a full solve, so the lower cost of PALM's iterations directly reduces the cost of replanning.

\subsection{Ablations}
We compare PALM with variants that remove the multiplier updates, fix the penalty coefficients, or replace the per-dimension constraints with a single squared-norm constraint, under the same computational budget (Appendix~\ref{app:ablations}).
Removing the multipliers drops SR by $6$ points and more than doubles the rollout loss.
PALM with fixed $\rho$ reaches similar SR only when $\rho$ is tuned carefully, and PALM w/ scalar constraint drops SR by $13$ points.

\section{Conclusion}
\label{sec:conclusion}

We have introduced PALM, a first-order augmented Lagrangian planner for multiple shooting in learned latent spaces. On Wall and PointMaze, PALM outperforms gradient-based baselines in open-loop planning, with the gap widening at longer horizons. CEM still reaches a higher final success rate, but PALM reaches high success earlier on the longest Wall crossing tasks. On PushT, all planners reach similar success rates. The per-instance goal loss comparison with the single shooting baseline shows that, on Wall and PointMaze, PALM avoids local minima.
Our results focus on open-loop planning. Future work should consider extending PALM to closed-loop MPC and combining it with sampling-based initialization or multiple PALM solves. Constraining shooting nodes to remain near the world model's training distribution to limit model exploitation is another promising direction. Our evaluation is limited to 2D environments with relatively low-dimensional action spaces; scaling to contact-rich 3D manipulation with longer horizons will test the limits of the current penalty and multiplier schedules. We evaluate PALM with a single world model architecture (DINO-WM); while the formulation is model-agnostic, its sensitivity to model fidelity and latent dimensionality remains to be characterized. All experiments are conducted in simulation; deploying PALM on a physical robot, where model mismatch is more severe, is a natural next step.

\subsection*{Acknowledgments}
We thank Jean Ponce, Matthieu Blanke, Mark Goldstein, Ying Wang, Quentin Le Lidec, and Hriday Ranka for fruitful discussions. This work was supported in part by AFOSR under grant FA95502310139, and by the Institute of Information \& Communications Technology Planning \& Evaluation (IITP) with a grant funded by the Ministry of Science and ICT (MSIT) of the Republic of Korea in connection with the Global AI Frontier Lab International Collaborative Research Agreement (No.~RS-2024-00469482 and No.~RS-2024-00509279).

\bibliography{references}
\bibliographystyle{plainnat}

\appendix
\section{Appendix}
\subsection{Evaluation sets}
\label{app:eval-sets}

\begin{table}[h]
\centering
\small
\caption{Evaluation sets. $k$ is the number of environment steps the expert takes from start to goal.}
\label{tab:eval-sets}
\begin{tabular}{lll c}
\toprule
Env & Difficulty axes & $k$ & Pairs per set \\
\midrule
Wall      & same side / crossing & $25, 30, 40, 50$ & 300 \\
PointMaze & passthrough          & $10, 15, 20, 25$ & 300 \\
          & rest                 & $25, 30, 35, 40$ & 300 \\
PushT     & translation $\{25, 50, 100\}$\,px $\times$ rotation $\{0.2, 0.8, 1.5\}$\,rad & $25$ & 284--300 \\
\bottomrule
\end{tabular}
\end{table}
\begin{figure}[htbp]
\centering
\begin{subfigure}[b]{0.32\textwidth}
\centering
\includegraphics[width=\linewidth]{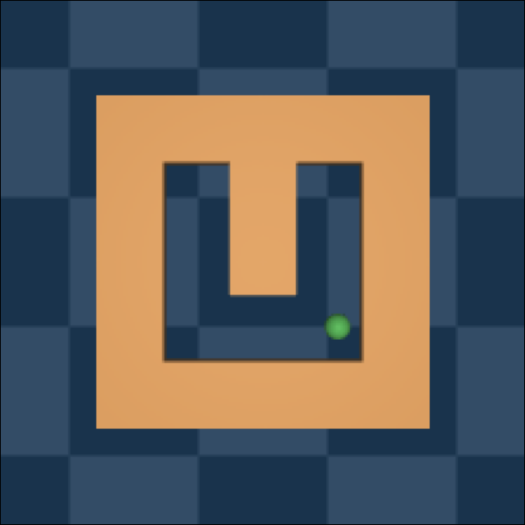}
\caption{PointMaze}
\end{subfigure}
\hfill
\begin{subfigure}[b]{0.32\textwidth}
\centering
\includegraphics[width=\linewidth]{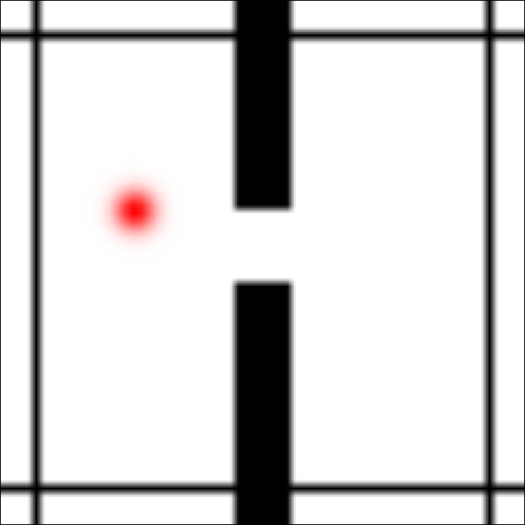}
\caption{Wall}
\end{subfigure}
\hfill
\begin{subfigure}[b]{0.32\textwidth}
\centering
\includegraphics[width=\linewidth]{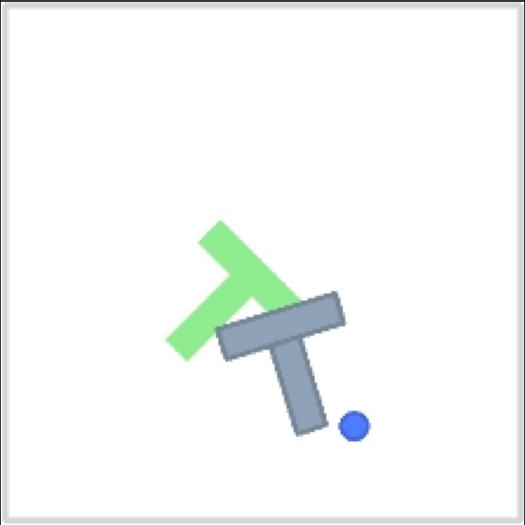}
\caption{PushT}
\end{subfigure}
\caption{Evaluation environments. \textbf{PointMaze}: a point-mass agent navigates through a maze to a goal location. \textbf{Wall}: an agent must reach a goal on the other side of a door. \textbf{PushT}: an agent must push a T-shaped block to a target pose.}
\label{fig:envs}
\end{figure}

\paragraph{Comparison with the standard protocol.}
In the protocol used by prior world model papers, the goal is the state reached $k$ steps after the start along a trajectory of the training dataset. These trajectories are not optimal: the agent may move back and forth or stay in place, so the goal can be close to the start even for large $k$. As a result, larger $k$ does not mean a harder task. In our sets, goals come from expert trajectories that move toward the goal at every step, so the start--goal distance grows with $k$.

\paragraph{Wall.}
The expert follows the shortest path at a constant speed of $1.2$ units per step, so the goal lies at a path distance of $1.2k$ from the start. Starts are sampled on a grid, among points that allow a path of this length, with a jitter of $\pm 0.5$. The goal is placed along the shortest path toward a random point that satisfies the task condition (same side or crossing).

\paragraph{PointMaze.}
The expert follows the shortest path through the maze cells at its maximum velocity. Starts are sampled uniformly in free space, with the ball at rest, and the expert heads to the farthest cell. For \emph{passthrough} goals, the goal is the state at step $k$, and pairs where the expert is braking at step $k$ are rejected. For \emph{rest} goals, the expert comes to rest at its target between steps $k-5$ and $k$.

\paragraph{PushT.}
The expert is a CEM planner with access to the true simulator, which searches $k=25$ steps toward a sampled target pose. Starts follow the environment's reset distribution. The goal is the pose reached by the expert, kept only if its translation and rotation fall within the set's ranges. Some sets therefore contain fewer than $300$ pairs ($284$ to $300$).

\paragraph{Validation and splits.}
Each set is split into $6$ disjoint subsets of $50$ pairs; for PushT sets with fewer than $300$ pairs, the last subset is smaller ($34$ to $46$ pairs). Reported success rates are the mean over the $6$ subsets, and $\pm$ is the standard deviation over them.

\subsection{Implementation details}
\label{app:impl}

\subsubsection{World model architecture}
\label{app:wm-architecture}
Our world model has four components: a frozen DINOv2-S visual encoder, a trainable CNN projector that compresses the visual features, proprioception and action encoders, and a latent predictor. The encoders and predictor architecture follow DINO-WM~\citep{zhou2025dinowm}.

\paragraph{Visual encoder.}
A frozen DINOv2-S backbone~\citep{dinov2} (\texttt{dinov2\_vits14}) maps $224\!\times\!224$ RGB observations to a $14\!\times\!14$ grid of $384$-dimensional patch tokens.

\paragraph{Projector.}
A two-layer 2-D CNN with layer norm ($3\!\times\!3$ kernels, stride $1$, padding $1$) reduces the channel dimension $384\!\to\!192\!\to\!8$, producing a $14\!\times\!14\!\times\!8$ latent. Spatial resolution is preserved.

\paragraph{Proprioception and action encoders.}
Each is a per-timestep linear projection (implemented as a $1\!\times\!1$ Conv1d) that maps its input vector to a $10$-dimensional embedding. The resulting embeddings are concatenated to the visual tokens along the channel dimension.

\paragraph{Latent predictor.}
The predictor $f$ is a ViT-style Transformer~\citep{dosovitskiy2021an} with depth $6$, $16$ heads of dimension $64$, MLP dimension $2048$, and dropout $0.1$. It uses learned temporal and spatial positional embeddings and applies causal masking across $H{=}3$ history frames. At each frame, the token concatenates the projected visual features, the proprioception embedding, and the action embedding; given the last $H$ frames, $f$ predicts the next-step latent as the last temporal token of its output. For planning, we use a history of $H=1$, so each constraint uses $f(z_t, u_t)$. Because the predictor is trained with causal masking, it also learns to predict from a single latent at the first temporal position. The formulation extends directly to a history of $H$ latents. Let $i_t = \max(0, t - H + 1)$. The dynamics constraints become $c_t = z_{t+1} - f(z_{i_t:t}, u_{i_t:t})$ for $t = 0, \dots, T-2$, and the goal term becomes $\|z_g - f(z_{i_{T-1}:T-1}, u_{i_{T-1}:T-1})\|_2^2$. Each constraint still calls $f$ once, and all constraints can still be evaluated in parallel.

\paragraph{Latent state.}
The latent state $z_t$ used for planning concatenates the flattened projected visual features ($14\times14\times8 = 1568$ dimensions) and the proprioception embedding ($10$ dimensions), so $n = 1578$.

\subsubsection{World model training}
\label{app:wm-training}
We train the projector, predictor, action encoder, and 
proprioception encoder jointly while keeping the DINOv2 backbone 
frozen. We use Adam~\citep{kingma2014adam} with separate learning 
rates per component: $5\!\times\!10^{-4}$ for the predictor, 
$5\!\times\!10^{-4}$ for the action and proprioception encoders, 
$3\!\times\!10^{-4}$ for the decoder (used only for visualisation; not involved in projector or predictor training), and $1\!\times\!10^{-6}$ 
for the projector. No learning-rate scheduler is used. We train 
with batch size $32$ on $224\!\times\!224$ images at frameskip 
$5$, using the offline trajectories from~\citep{zhou2025dinowm} 
with a $0.9{:}0.1$ train/validation split. PushT is trained for 
$2$ epochs given the larger dataset; PointMaze and Wall are 
trained for $100$ epochs. Actions are normalised before being passed to the action encoder.

\subsubsection{Action spaces}
\label{app:action-distribution}
All environments have 2-dimensional continuous actions. Since each planned action concatenates $5$ environment actions (frameskip $5$), planners optimize $10$-dimensional actions.
\begin{description}
  \item[Wall] Displacement $(\Delta x, \Delta y)$ of the agent; the environment applies $\mathbf{p}_{t+1} = \mathbf{p}_t + 2\,\mathbf{a}_t$, with collisions resolved geometrically. Bounds: $[-1.8, 1.8]$ per coordinate, the range of the dataset actions.
  \item[PointMaze] Force $(u_x, u_y)$ applied to the point mass. Bounds: $[-1, 1]$ per coordinate, the environment limits.
  \item[PushT] Relative target displacement $(\Delta x, \Delta y)$ of the agent in pixels, divided by $100$; the environment moves the agent toward the target with PD control. Bounds: $[-0.34, 0.35]$ per coordinate, the $95\%$ quantile range of the dataset actions.
\end{description}

\subsubsection{PALM planner}
\label{app:impl-palm}
Our world model has two modalities, visual ($v$) and proprioceptive ($p$), with dimensions $n_v = 1568$ and $n_p = 10$. We set $S_m = I/\sqrt{n_m}$, so that $\|c_t^m\|_2^2$ is the mean squared prediction error per coordinate of modality $m$.
PALM minimizes the augmented Lagrangian of Eq.~\ref{eq:ms_al}, with the goal term scaled like the residuals, $\frac{\alpha_g}{2}\sum_m \|c_{T-1}^m\|_2^2$, where $c_{T-1}^m$ is the terminal residual of Algorithm~\ref{algo:PALM}. The goal weight grows with the horizon, $\alpha_g = 10^4 \cdot \max(1, T-4)$, and is fixed during optimization.
Hyperparameters used in the reported runs are listed in Table~\ref{tab:PALM-hparams}.

\ifarxiv\else

\fi

\paragraph{Tolerance floor $\tau_\mathrm{min}$.}
We set $\tau_{\min}^m$ to half the median one-step prediction error of the world model on held-out transitions, measured as the mean squared error per coordinate of modality $m$.

\paragraph{Tolerances.}
The tolerances are initialized from the residuals after the first inner loop: $\tau_t^m = \max(r\|c_t^m\|_2^2, \tau_{\min}^m)$ for all $t$ and $m$ (Algorithm~\ref{algo:PALM}). The tolerance floor also gates the multiplier update: when the penalty is not increased, $\lambda_t^m$ is updated only if $\|c_t^m\|_2^2 \geq \tau_{\min}^m$.

\paragraph{Penalty coefficients.}
Penalty coefficients are initialized at $\rho_{\mathrm{init}} = 1$ for all $t$ and $m$ and multiplied by $\gamma = 5$ when the growth condition is met, up to $\rho_{\mathrm{limit}} = 2\times10^4$.

\paragraph{Learning rates.}
We use two separate Adam optimizers, one for the states $\boldsymbol{z}$ and one for the actions $\boldsymbol{u}$, with learning rates $\mathrm{lr}_z$ and $\mathrm{lr}_a$ (Table~\ref{tab:PALM-hparams}). Both are decayed by a factor of $0.99$ every $10$ outer iterations.

\begin{table}[t]
\centering
\small
\begin{tabular}{lccc}
\toprule
\textbf{Parameter} & \textbf{Wall} & \textbf{PointMaze} & \textbf{PushT} \\
\midrule
Action learning rate $\mathrm{lr}_a$
    & $10^{-2}$ & $2\times10^{-1}$ & $2\times10^{-2}$ \\
Environment action bounds
    & $[-1.8,1.8]$ & $[-1,1]$ & $[-0.34,0.35]$ \\
Visual tolerance floor $\tau_{\min}^{v}$
    & $6\times10^{-4}$ & $6\times10^{-4}$ & $1.95\times10^{-3}$ \\
Proprioceptive tolerance floor $\tau_{\min}^{p}$
    & $7.4\times10^{-5}$ & $1.1\times10^{-3}$ & $4.45\times10^{-5}$ \\
\midrule
Latent learning rate $\mathrm{lr}_z$
    & \multicolumn{3}{c}{$1$} \\
Inner Adam steps $K$
    & \multicolumn{3}{c}{$5$} \\
Maximum outer iterations $K_{\max}$
    & \multicolumn{3}{c}{$800$} \\
Learning-rate decay
    & \multicolumn{3}{c}{$\times0.99$ every $10$ outer iterations} \\
Action initialization
    & \multicolumn{3}{c}{$\mathcal{N}(0,I)$} \\
Latent initialization
    & \multicolumn{3}{c}{Interpolation with orthogonal Gaussian noise} \\
Latent initialization noise scale
    & \multicolumn{3}{c}{$0.95$} \\
\midrule
Goal weight $\alpha_g$
    & \multicolumn{3}{c}{$10^4\cdot\max(1,T-4)$} \\
Action regularization $\alpha_u$
    & \multicolumn{3}{c}{$0$} \\
Initial penalty $\rho_{\mathrm{init}}$
    & \multicolumn{3}{c}{$1$} \\
Penalty growth factor $\gamma$
    & \multicolumn{3}{c}{$5$} \\
Penalty cap $\rho_{\mathrm{limit}}$
    & \multicolumn{3}{c}{$2\times10^4$} \\
Multiplier step $\eta$
    & \multicolumn{3}{c}{$0.1$} \\
Initial multipliers
    & \multicolumn{3}{c}{$0$} \\
Tolerance calibration ratio $r$
    & \multicolumn{3}{c}{$0.95$} \\
Tolerance decrease / increase $\beta_-$ / $\beta_+$
    & \multicolumn{3}{c}{$\times0.5$ / $\times1.1$} \\
Stopping threshold $\tau_{\mathrm{conv}}$
    & \multicolumn{3}{c}{$10^{-3}$} \\
\bottomrule
\end{tabular}
\caption{PALM hyperparameters. Action bounds are per coordinate, before normalization; on PushT they are the 95\% quantile range of the dataset actions.}
\label{tab:PALM-hparams}
\end{table}

\subsubsection{GRASP planner}
\label{app:impl-grasp}

GRASP fixes $z_0$ to the initial latent and $z_T=z_g$ to the goal,
and optimizes the actions $\boldsymbol{u}=[u_0,\ldots,u_{T-1}]$
and intermediate lifted states
$\boldsymbol{z}=[z_1,\ldots,z_{T-1}]$.
Let
\begin{equation}
    \hat z_{t+1}
    =
    f\bigl(\operatorname{sg}(z_t),u_t\bigr),
\end{equation}
where $\operatorname{sg}$ denotes the stop-gradient operator. Under the supplied
GRASP configuration, the lifted objective is
\begin{equation}
\label{eq:grasp_objective}
\min_{\boldsymbol{u},\boldsymbol{z}}\;
\frac{1}{T}\sum_{t=0}^{T-1}
    \left\|\hat z_{t+1}-z_{t+1}\right\|_2^2
+
\frac{1}{T-1}\sum_{t=0}^{T-2}
    \left\|\hat z_{t+1}-z_g\right\|_2^2.
\end{equation}
The predictor receives $\operatorname{sg}(z_t)$ as its state input, so gradients do not propagate through $z_t$. GRASP additionally injects noise into the lifted states during optimization.

Every $K_{\mathrm{sync}}=100$ lifted updates, GRASP refines the current
action sequence using $25$ steps of single-shooting Adam. Starting from
the current actions, it autoregressively rolls out the predictor from
$z_0$ and minimizes the terminal latent distance
\begin{equation}
\label{eq:grasp_gd_objective}
    \min_{\boldsymbol{u}}\;
    \left\|f^{[T]}(z_0,\boldsymbol{u})-z_g\right\|_2^2.
\end{equation}
The lifted states are held fixed and do not enter this refinement
objective.
The refined actions are kept only if they lower the terminal latent loss; otherwise, the actions preceding the refinement are restored.
We terminate GRASP immediately after the last scheduled refinement: the tenth on Wall and PushT ($1{,}001$ lifted updates and $10\times25$ refinement updates), and the thirtieth on PointMaze ($3{,}001$ lifted updates and $30\times25$ refinement updates).
The original GRASP evaluation protocol periodically executes
intermediate plans in the simulator and counts an instance as successful if any of these plans succeeds. This uses the simulator for evaluation, which is unavailable to the planner in the open-loop setting. We therefore query the
simulator only once, after optimization, to evaluate the final
retained action sequence. In our experiments, allowing additional refinement phases caused the actions to leave the training distribution and substantially reduced success.

We run GRASP with the same trained world model, action representation,
planning instances, and planning horizons as the other planners.

For the main comparison, we use the default GRASP configuration without action projection on Wall and PushT. On PointMaze, we project actions to the environment action space $[-1, 1]$ after each lifted update and each refinement step. 

\subsubsection{LatCo planner}
\label{app:impl-latco}
We adapt the deterministic LatCo planner~\citep{rybkin2020modellatco} by replacing its learned reward objective with our terminal latent goal loss. With $\hat z_0 = z_0$ fixed, it optimizes the lifted states $\hat z_{1:T}$ and actions $u_{0:T-1}$ using the weighted least-squares objective
\begin{equation}
\Phi =
\kappa^2\left[
\|S(\hat z_T-z_g)\|_2^2+
\sum_{t=0}^{T-1}\left(
\mu_t\|S(\hat z_{t+1}-f(\hat z_t,u_t))\|_2^2+
\nu_t\|[|\tilde u_t|-1]_+\|_2^2
\right)\right],
\end{equation}
where $S$ scales the visual and proprioceptive residuals by the inverse square roots of their respective dimensions, $\tilde u_t$ maps the action bounds to $[-1,1]$, $\mu_t$ and $\nu_t$ are scalar dynamics and action multipliers, and
$\kappa=(1+T^{-1}\sum_t\sqrt{\mu_t}+T^{-1}\sum_t\sqrt{\nu_t})^{-1}$.
Following LatCo, each iteration takes one damped Gauss--Newton step on states and actions, then updates each multiplier with the log-ratio rule
\begin{equation}
\mu_t \leftarrow \mu_t\left(1 + \eta \log_{10}\frac{r_t + 0.1\,\tau}{\tau}\right),
\end{equation}
where $r_t$ is the corresponding squared residual and $\tau$ its threshold ($\tau_{\mathrm{dyn}}$ for $\mu_t$, $\tau_{\mathrm{act}}$ for $\nu_t$).
The original LatCo uses the latent model of PlaNet~\citep{hafner2019planet}, whose state has $230$ dimensions ($200$ deterministic and $30$ stochastic); our latent state has $1578$ dimensions ($1568$ visual and $10$ proprioceptive). We use matrix-free conjugate gradients to solve the Gauss--Newton system for this larger latent state.
We run the planner for $50$ iterations and execute its final action sequence open loop. Hyperparameters are in Table~\ref{tab:baseline-hparams}.

\subsubsection{Baseline hyperparameters}
All baselines share the same planning horizon and the same trained world model. For GRASP, we use the hyperparameters of the reference implementation; a small learning-rate sweep on PointMaze did not improve over them. For LatCo, we use the damping of the original implementation. For MPPI, we use the implementation of stable-worldmodel~\citep{maes2026stable} and keep its default hyperparameters; we only increase the number of iterations from $30$ to $100$ so that MPPI uses the same budget as CEM.

\begin{table}[h]
\centering
\small
\begin{tabular}{lll}
\toprule
\textbf{Planner} & \textbf{Parameter} & \textbf{Value} \\
\midrule
SS-Grad & Optimizer & Adam \\
& LR (Wall, PushT / PointMaze) & $0.1$ / $0.5$ \\
& Action penalty $\alpha_u$ (Wall, PushT / PointMaze) & $0.01$ / $0.1$ \\
& Iterations & $500$ \\
\midrule
CEM & Population / elites & $300$ / $30$ \\
& Initial mean / std & $0$ / $1$ (normalized actions) \\
& Update & mean and std of the elites \\
& Iterations & $100$ \\
\midrule
MPPI & Samples / elites & $300$ / $30$ \\
& Noise std $\sigma$ / temperature & $1$ / $0.5$ (normalized actions) \\
& Update & weighted mean of the elites, fixed $\sigma$ \\
& Iterations & $100$ \\
\midrule
LatCo & Primal step & damped Gauss--Newton (damping $10^{-3}$) \\
& Linear solver & CG, max.\ $50$ iterations, rel.\ tol.\ $10^{-6}$ \\
& Multiplier step $\eta$ & $0.1$ \\
& Thresholds $\tau_{\mathrm{dyn}}$ / $\tau_{\mathrm{act}}$ & $10^{-2}$ / $5\times10^{-3}$ \\
& Initial multipliers $\mu_t$ / $\nu_t$ & $1$ / $1$ \\
& State / action init. & linear interpolation / $\mathcal{N}(0, 0.1^2)$ \\
& Iterations & $50$ \\
& Action bounds & same as PALM \\
\midrule
GRASP & Optimizer & Adam (joint over $z, u$) \\
& LR ($z$ / $u$) & $0.1$ / $10^{-3}$ \\
& Dynamics penalty weight & $1$ \\
& State-noise scale / max & $0.5$ / $1.0$ \\
& State / action init. & cylinder ($0.95$) / $\mathcal{N}(0, 0.01^2)$ \\
& Refinement interval & $100$ updates \\
& Refinement steps / LR & $25$ / $0.1$ \\
& Lifted updates (Wall, PushT / PointMaze) & $1{,}001$ / $3{,}001$ \\
& Action bounds (Wall, PushT / PointMaze) & none / $[-1, 1]$ \\
\bottomrule
\end{tabular}
\caption{Baseline planner hyperparameters.}
\label{tab:baseline-hparams}
\end{table}

\subsubsection{Planning protocol}
Each planning episode begins from a latent $z_0$ encoded from the start observation and a goal latent $z_g$ encoded from the goal observation of a start--goal pair (Appendix~\ref{app:eval-sets}). The optimized action sequence $u_{0:T-1}$ is executed in the simulator without replanning. Each planned action concatenates $5$ environment actions, executed one per step, so a plan of $T$ actions covers $5T$ environment steps.
Episodes are optimized in batches of $50$. For PALM, an episode that meets the stopping criterion is frozen, and the remaining episodes of the batch continue until they converge or reach the maximum number of iterations.
LatCo solves one episode at a time.

\subsubsection{Success criteria}
\label{app:sr-thresholds}
On Wall and PointMaze, we use the success criteria of DINO-WM~\citep{zhou2025dinowm}. On PushT, only the pose of the T-shaped block is scored:
\begin{itemize}
\item \textbf{PointMaze}: the agent's coordinates are within 
$0.5$ environment units of the goal.
\item \textbf{Wall}: the agent's coordinates are within $4.5$ 
pixels of the goal in a $65\!\times\!65$ rendering.
\item \textbf{PushT}: the position error of the T-block
$\|\Delta\mathrm{T}_{xy}\|_2$ is 
within $20$ pixels in a $512\!\times\!512$ frame, \emph{and} 
the orientation error of the T-block is within $\pi/9$ rad.
\end{itemize}

\subsubsection{Compute and reproducibility}
\label{app:compute}
All planning experiments were run on a single NVIDIA A100 GPU per evaluation, with batches of $50$ episodes in bf16 precision. Each planner evaluates all start--goal pairs of each set ($284$ to $300$), split into $6$ groups of at most $50$. We report the mean $\pm$ std over $3$ seeds, except for success rate against planning time and the PushT per-set results, where we report the mean $\pm$ std over the $6$ groups of one seed. Wall-clock times include only the planner's optimization, not model loading, environment construction, or plan execution. Code, configuration files, and trained world-model checkpoints will be released upon publication.

\subsection{Ablations}
\label{app:ablations}
All variants use the same budget as PALM ($K_{\max}=800$ outer iterations of $K=5$ Adam steps). We report the dynamics residual $\frac{1}{T-1}\sum\limits_{t=0}^{T-2}\|c_t\|_2^2$ and the rollout loss $\|f^{[T]}(z_0,\boldsymbol{u})-z_g\|_2^2$, the goal loss of the forward rollout of the planned actions.
\paragraph{PALM w/o multipliers.}
We solve problem~\ref{eq:ms_objective} with a quadratic penalty method~\citep{nocedal2006numerical, bertsekas2014constrained}: we add the squared dynamics residuals, weighted by the penalty coefficients $\rho_t$, to the objective. Each primal step solves
\begin{equation}
\label{eq:abl_penalty}
\min_{\boldsymbol{u}, \boldsymbol{z}}\;
\frac{\alpha_g}{2}\|z_g-f(z_{T-1},u_{T-1})\|_2^2
+\frac{\alpha_u}{Td}\sum_{t=0}^{T-1}\|u_t\|_2^2
+\sum_{t=0}^{T-2}\frac{\rho_t}{2}\|c_t\|_2^2
\;\;\text{s.t.}\;\;
u_t\in\mathcal{U}.
\end{equation}
We test two versions of this: PALM w/o multipliers, fixed $\rho$, where penalty coefficients are kept fixed ($\rho_t = 5\cdot10^3$, the best value in Table~\ref{tab:abl_rho_sweep}), and PALM w/o multipliers, where the penalty coefficients grow like in PALM. In the first version, the dual step only updates the tolerances, which are used in the stopping criterion. In the second version, the dual step updates the penalty coefficients and tolerances as in PALM (Algorithm~\ref{algo:PALM}), with $\lambda_t = 0$.
\paragraph{PALM w/ fixed $\rho$.}
We solve problem~\ref{eq:ms_objective} with the method of multipliers, as in PALM, but we keep the penalty coefficients fixed during optimization ($\rho_t = 5\cdot10^3$, with $\rho_{\mathrm{limit}} = \rho_t$ so that the multipliers are updated at every outer iteration). Each primal step solves
\begin{equation}
\label{eq:abl_fixed_rho}
\min_{\boldsymbol{u}, \boldsymbol{z}}\;
\frac{\alpha_g}{2}\|z_g-f(z_{T-1},u_{T-1})\|_2^2
+\frac{\alpha_u}{Td}\sum_{t=0}^{T-1}\|u_t\|_2^2
+\sum_{t=0}^{T-2}\lambda_t^\top c_t
+\sum_{t=0}^{T-2}\frac{\rho_t}{2}\|c_t\|_2^2
\;\;\text{s.t.}\;\;
u_t\in\mathcal{U}.
\end{equation}
The dual step updates the multipliers as $\lambda_t \leftarrow \lambda_t + \eta\rho_t c_t$.
\paragraph{PALM w/ scalar constraints.}
We replace the dynamics constraints $c_t = 0$ of problem~\ref{eq:ms_objective} with the scalar constraints $\|c_t\|_2^2 = 0$, as in LatCo~\citep{rybkin2020modellatco}, and solve the problem with PALM. Each constraint has one scalar multiplier $\lambda_t \in \mathbb{R}$, and each primal step minimizes
\begin{equation}
\label{eq:abl_squared}
\min_{\boldsymbol{u}, \boldsymbol{z}}\;
\frac{\alpha_g}{2}\|z_g-f(z_{T-1},u_{T-1})\|_2^2
+\frac{\alpha_u}{Td}\sum_{t=0}^{T-1}\|u_t\|_2^2
+\sum_{t=0}^{T-2}\lambda_t \|c_t\|_2^2
+\sum_{t=0}^{T-2}\frac{\rho_t}{2}\|c_t\|_2^4
\;\;\text{s.t.}\;\;
u_t\in\mathcal{U}.
\end{equation}
The dual step updates the multipliers as $\lambda_t \leftarrow \lambda_t + \eta\rho_t \|c_t\|_2^2$ and the penalty coefficients with the same schedule as PALM (Section~\ref{sec:palm}).

\begin{table}[h]
    \centering
    \small
    \caption{Ablation of PALM components, averaged over the $25$ evaluation sets of Table~\ref{tab:success_rates}. Mean $\pm$ std over $3$ seeds.}
    \label{tab:ablations}
    \resizebox{\linewidth}{!}{%
    \begin{tabular}{lccccccc}
    \toprule
    Variant & $\lambda$ & $\rho$ & Constraint & SR (\%) $\uparrow$ & Dyn.\ residual ($\times10^{-3}$) $\downarrow$ & Rollout loss ($\times10^{-2}$) $\downarrow$ \\
    \midrule
    PALM w/o multipliers               & $\times$ & adaptive & per dim. & $68.2 \pm 0.4$ & $2.35 \pm 0.42$ & $10.8 \pm 0.1$ \\
    PALM w/o multipliers, fixed $\rho$ & $\times$ & fixed    & per dim. & $65.6 \pm 0.1$ & $4.07 \pm 0.57$ & $11.4 \pm 0.3$ \\
    PALM w/ fixed $\rho$               & \checkmark & fixed  & per dim. & $73.5 \pm 0.2$ & $4.70 \pm 0.38$ & $4.71 \pm 0.19$ \\
    PALM w/ scalar constraints         & \checkmark & adaptive & $\|c_t\|_2^2=0$ & $61.1 \pm 0.5$ & $\mathbf{1.77 \pm 0.28}$ & $14.4 \pm 0.1$ \\
    PALM                               & \checkmark & adaptive & per dim. & $\mathbf{74.1 \pm 0.1}$ & $2.23 \pm 0.04$ & $\mathbf{4.65 \pm 0.11}$ \\
    \bottomrule
    \end{tabular}
    }
\end{table}

\begin{table}[h]
    \centering
    \small
    \caption{Success rate (\%) of PALM w/o multipliers, fixed $\rho$ and PALM w/ fixed $\rho$ for different values of $\rho$, averaged over the $25$ evaluation sets of Table~\ref{tab:success_rates}. Mean $\pm$ std over $3$ seeds.}
    \label{tab:abl_rho_sweep}
    \begin{tabular}{lcccc}
    \toprule
    $\rho$ & $1$ & $5\cdot10^3$ & $10^4$ & $2\cdot10^4$ \\
    \midrule
    PALM w/o multipliers, fixed $\rho$ & $50.8 \pm 0.9$ & $\mathbf{65.6 \pm 0.9}$ & $62.9 \pm 1.0$ & $60.5 \pm 0.8$ \\
    PALM w/ fixed $\rho$               & $32.9 \pm 1.2$ & $\mathbf{73.2 \pm 1.4}$ & -- & $70.3 \pm 1.6$ \\
    \bottomrule
    \end{tabular}
\end{table}

From Table~\ref{tab:ablations}, we see that removing the multipliers, which turns PALM into a quadratic penalty method (while keeping adaptive penalty coefficients $\rho$), drops SR by $6$ points and more than doubles the rollout loss.
With fixed $\rho$ and no multipliers, SR ranges from $50.8$ to $65.6$ for $\rho$ from $1$ to $2\cdot10^4$ (Table~\ref{tab:abl_rho_sweep}), and stays below PALM w/o multipliers with adaptive $\rho$.
PALM with fixed $\rho$ reaches similar SR when $\rho$ is tuned carefully ($\rho=5 \cdot 10^3$). When not tuned carefully (e.g., $\rho=1$), SR drops by $40$ points relative to tuned $\rho$ (Table~\ref{tab:abl_rho_sweep}). Even when tuned carefully, the dynamics residual is $2.1\times$ higher than with PALM (as a result, the stopping criterion rarely fires so the planner usually runs for $800$ iterations). When using PALM, the value of $\rho_{\text{init}}$ has little impact on SR because of the adaptive schedule (SR stays between $71.4$ and $74.4$ for $\rho_{\text{init}}$ from $10^{-2}$ to $5 \cdot 10^3$). With fixed $\rho$, SR ranges from $32.9$ to $73.2$ for $\rho$ from $1$ to $2\cdot10^4$.
Having one constraint per latent dimension is also better than having a single squared norm constraint: PALM w/ scalar constraints drops SR by $13$ points.

\subsection{Additional results}
\label{app:more-results}
\begin{figure}[h]
\centering
\includegraphics[width=\linewidth]{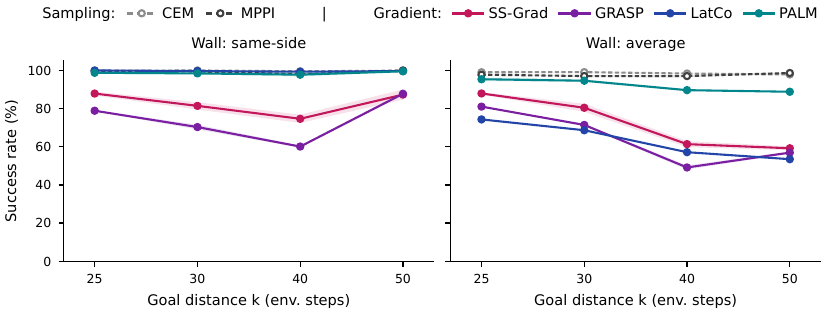}
\caption{Success rate on Wall as a function of the goal distance $k$ (environment steps), with planning horizon $T = k/5$. Left: start and goal are on the same side of the wall. Right: average of same-side and crossing tasks. Mean $\pm$ std over $3$ seeds, and LatCo uses one seed.}
\label{fig:wall_same_avg}
\end{figure}

\begin{figure}[h]
\centering
\includegraphics[width=0.8\linewidth]{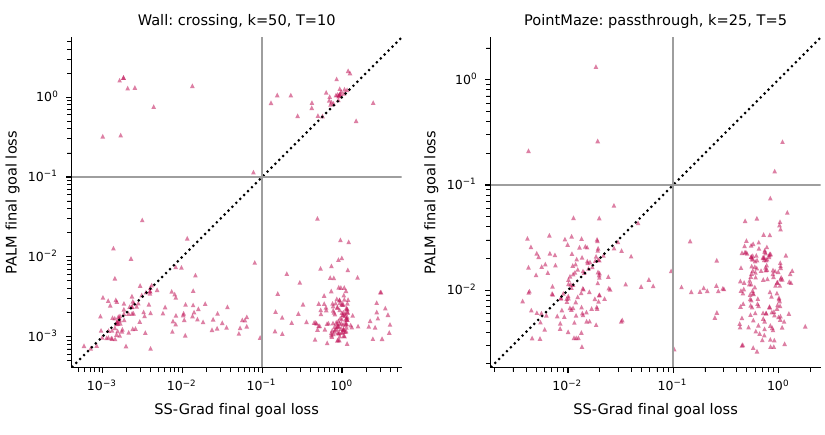}
\caption{Final goal loss of PALM against SS-Grad, one point per start--goal pair ($300$ pairs per set). Points below the diagonal are pairs where PALM found actions with a lower goal loss. Grey lines mark a goal loss of $0.1$.}
\label{fig:scatter-cost}
\end{figure}

\begin{figure}[h]
\centering
\includegraphics[width=0.4\linewidth]{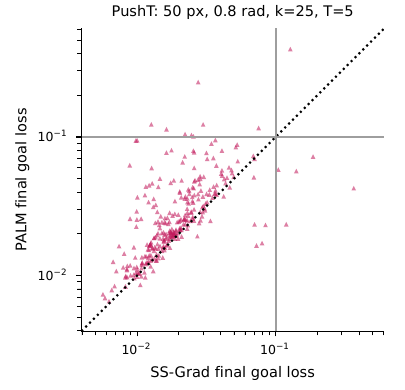}
\caption{Final goal loss of PALM against SS-Grad on PushT ($50$\,px, $0.8$\,rad, $T=5$), one point per start--goal pair. Points below the diagonal are pairs where PALM found actions with a lower goal loss. Grey lines mark a goal loss of $0.1$.}
\label{fig:scatter-cost-pusht}
\end{figure}

\begin{figure}[h]
    \centering
    \includegraphics[width=\linewidth]{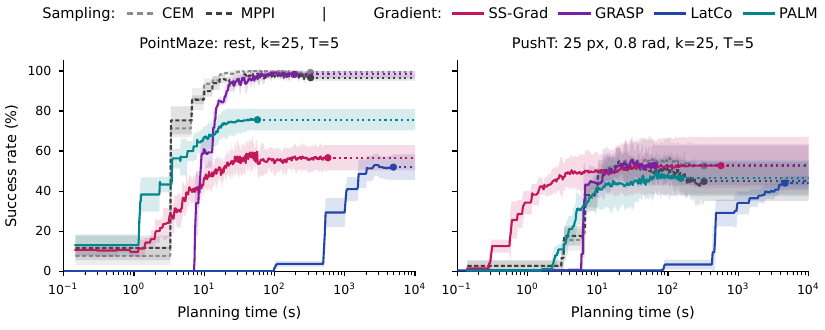}
        \caption{Success rate as a function of wall-clock planning time, for a batch of $50$ start--goal pairs on one NVIDIA A100. LatCo solves the $50$ pairs one at a time. Mean $\pm$ std over $6$ groups of $50$ pairs. After a planner stops, its final success rate is held (dotted).}
    \label{fig:sr_vs_time_more}
\end{figure}

Figure~\ref{fig:wall_same_avg} (left) shows Wall tasks where start and goal are on the same side of the wall, and Figure~\ref{fig:wall_same_avg} (right) the average over both same-side and crossing tasks.
On same-side tasks, PALM and CEM stay above $96\%$ at all distances, while SS-Grad and GRASP drop to $74.7\%$ and $60.1\%$ at $k=40$.
On PushT (Table~\ref{tab:pusht_sets}), success rate decreases with both translation and rotation for all planners; PALM goes from $70.0\%$ at $0.2$\,rad and $25$\,px to $10.0\%$ at $1.5$\,rad and $100$\,px.
All planners reach similar success rates on each set. PALM is $0.3$ to $11.4$ points below the best baseline; the gap is at most $3.7$ points on seven of the nine sets, and larger on the $25$\,px sets at $0.8$\,rad ($6.5$ points) and $1.5$\,rad ($11.4$ points).
Figure~\ref{fig:scatter-cost-pusht} compares the final goal loss of PALM and SS-Grad on one PushT set: unlike on Wall and PointMaze (Figure~\ref{fig:scatter-cost}), SS-Grad rarely stalls at a high goal loss, and PALM ends with a slightly higher goal loss on most pairs.
Figure~\ref{fig:sr_vs_time_more} shows success rate as a function of planning time on PushT and PointMaze rest goals.
On PushT, all planners reach a similar final success rate and SS-Grad is the fastest.
On PointMaze rest goals at $k=25$, CEM, MPPI and GRASP reach a higher final success rate than PALM.

\begin{table}[h]                                                                          
    \centering                                                                              
    \small                                                                                  
    \caption{Success rate (\%) on each PushT set ($k=25$, $T=5$). CEM is sampling-based; the other planners are gradient-based. Bold: best gradient-based planner. Mean $\pm$ std over
  $6$ groups of $50$ start--goal pairs ($284$--$300$ pairs per set).}                       
    \label{tab:pusht_sets}                                                                  
    \begin{tabular}{llccccc}                                                                
    \toprule                                                                                
    Rotation & Translation & CEM & SS-Grad & GRASP & LatCo & PALM \\                        
    \midrule                                                                                
    $0.2$\,rad & $25$\,px  & $73.3 \pm 5.8$ & $\mathbf{71.7 \pm 5.2}$ & $71.0 \pm 6.0$ & $60.0 \pm 6.3$ & $70.0 \pm 6.5$ \\
               & $50$\,px  & $51.7 \pm 5.7$ & $\mathbf{53.3 \pm 6.4}$ & $50.0 \pm 6.1$ & $42.7 \pm 6.9$ & $53.0 \pm 8.7$ \\
               & $100$\,px & $40.7 \pm 6.4$ & $\mathbf{40.7 \pm 2.5}$ & $37.7 \pm 4.2$ & $26.0 \pm 4.3$ & $40.0 \pm 10.3$ \\
    \midrule                                                                                
    $0.8$\,rad & $25$\,px  & $52.6 \pm 11.0$ & $52.3 \pm 13.3$ & $\mathbf{52.9 \pm 10.0}$ & $44.0 \pm 3.4$ & $46.4 \pm 9.0$ \\
               & $50$\,px  & $46.7 \pm 5.8$ & $\mathbf{47.3 \pm 2.5}$ & $41.3 \pm 5.8$ & $40.0 \pm 2.6$ & $44.7 \pm 8.0$ \\
               & $100$\,px & $30.3 \pm 5.0$ & $\mathbf{31.7 \pm 3.1}$ & $27.7 \pm 5.3$ & $24.7 \pm 1.5$ & $28.0 \pm 3.5$ \\
    \midrule                                                                                
    $1.5$\,rad & $25$\,px  & $32.3 \pm 8.6$ & $\mathbf{33.2 \pm 6.0}$ & $30.6 \pm 7.5$ & $8.1 \pm 2.1$ & $21.8 \pm 4.7$ \\
               & $50$\,px  & $23.6 \pm 2.7$ & $21.4 \pm 3.2$ & $\mathbf{21.9 \pm 7.3}$ & $7.3 \pm 3.6$ & $20.1 \pm 6.4$ \\
               & $100$\,px & $12.0 \pm 4.2$ & $\mathbf{12.0 \pm 3.5}$ & $11.0 \pm 3.8$ & $6.7 \pm 1.5$ & $10.0 \pm 3.8$ \\
    \bottomrule                                                                             
    \end{tabular}                                                                           
  \end{table}

\begin{figure}[h]
    \centering
    \includegraphics[width=1\linewidth]{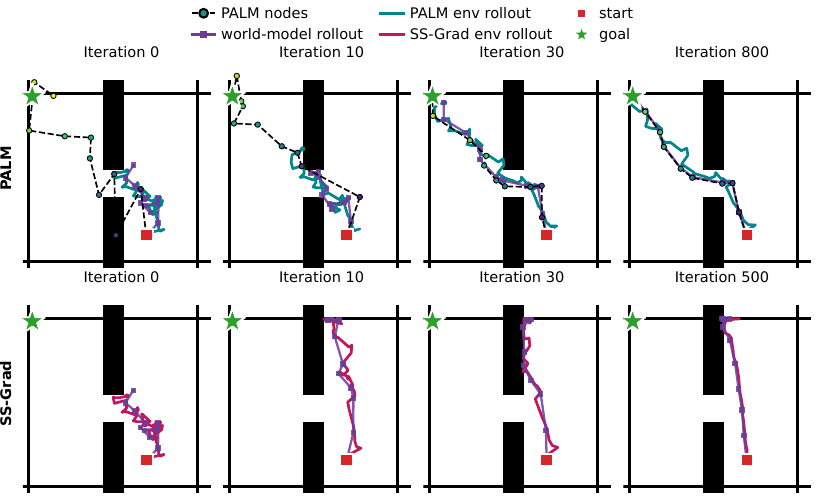}
    \caption{PALM vs. single shooting (SS-Grad) on a Wall crossing task. PALM optimizes intermediate states (nodes, colored by timestep) together with actions. Early iterations allow infeasible trajectories, such as nodes inside the wall, which lets the plan find the door. Multiplier updates then enforce the dynamics, and both the final world-model and environment rollouts reach the goal. SS-Grad optimizes actions through the rollout and gets stuck against the wall.}
    \label{fig:wall_plan}
\end{figure}

\begin{figure}[h]
    \centering
    \includegraphics[width=\linewidth]{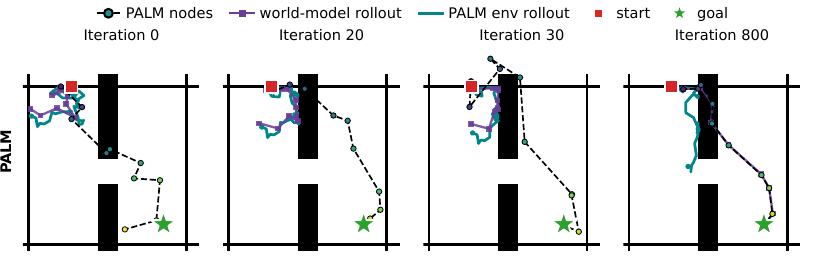}
    \caption{A Wall crossing task ($k=50$, $T=10$) where PALM fails. Same layout as the PALM row of Figure~\ref{fig:wall_plan}. At the last iteration, the nodes and the world-model rollout pass through the wall and reach the goal, but the environment rollout is blocked by the wall: the plan is consistent with the world model but not feasible in the environment.}
    \label{fig:wall_plan_failure}
\end{figure}

\subsection{Additional analysis}
\label{app:analysis}
\subsubsection{Final residuals and stopping conditions of PALM}
\label{app:palm-residuals}
Table~\ref{tab:palm-residuals} reports the final per-instance maximum dynamics residuals per modality, the frequencies of each termination condition, and the maximum gap between the shooting nodes and the forward rollout of the planned actions, relative to the start--goal distance ($\max_{1 \le t \le T-1} \|z_t - f^{[t]}(z_0,\boldsymbol{u})\|_2 / \|z_g - z_0\|_2$). We report the average over all sets, and also the hardest set of each task.
PALM stops when (i) all residuals (including the terminal goal residual, which is enforced as penalty only) fall below $\tau_{\mathrm{conv}}$, (ii) all intermediate tolerances reach their floors $\tau^m_{\min}$, or (iii) after it has run for $K_{\max} = 800$ outer iterations. Condition (ii) is the most frequent on Wall and PointMaze. This is an approximate feasibility criterion, but because we set $\tau^m_{\min}$ based on the one-step prediction error of the world model, PALM stops when the plan is consistent with the dynamics, up to the accuracy of the model.
Table~\ref{tab:palm-residuals} shows that, at the end of planning, the dynamics residuals are close to the floor on Wall and PointMaze (at most $1.3\times$), including on the hardest sets. On Wall, the forward rollout stays close to the shooting nodes (gap $\leq 4\%$ of the start--goal distance). On PointMaze, small errors at each step add up, and the rollout drifts from the nodes ($23\%$, $34\%$ on the hardest set). On PushT, residuals stay higher, and PALM often stops at the iteration limit.

\begin{table}[h]
    \centering
    \small
    \caption{Final dynamics residuals, frequency of each stopping condition, and maximum node--rollout gap for PALM.}
    \label{tab:palm-residuals}
    \resizebox{\linewidth}{!}{%
    \begin{tabular}{lccccccc}
    \toprule
    & SR (\%) $\uparrow$ & \multicolumn{2}{c}{Max res.\ / $\tau_{\min}$ $\downarrow$} & \multicolumn{3}{c}{Stopping condition (\%)} & Max node--rollout \\
    \cmidrule(lr){3-4} \cmidrule(lr){5-7}
    & & visual & proprio & (i) & (ii) & (iii) & gap $\downarrow$ \\
    \midrule
    \multicolumn{8}{l}{Average over sets} \\
    \cmidrule(lr){1-8}
    Wall      & $92.1 \pm 0.1$ & $0.54 \pm 0.00$ & $0.98 \pm 0.01$ & $21.6 \pm 0.1$ & $72.7 \pm 0.1$ & $5.7 \pm 0.2$  & $0.033 \pm 0.000$ \\
    PointMaze & $74.3 \pm 0.3$ & $1.17 \pm 0.01$ & $0.56 \pm 0.01$ & $0.0 \pm 0.0$  & $94.1 \pm 0.2$ & $5.9 \pm 0.2$  & $0.228 \pm 0.001$ \\
    PushT     & $37.6 \pm 0.3$ & $0.80 \pm 0.01$ & $3.70 \pm 0.34$ & $0.0 \pm 0.0$  & $51.8 \pm 0.7$ & $48.2 \pm 0.7$ & $0.152 \pm 0.001$ \\
    \midrule
    \multicolumn{8}{l}{Hardest set per env} \\
    \cmidrule(lr){1-8}
    Wall crossing, $k=50$       & $78.1 \pm 0.7$ & $0.62 \pm 0.01$ & $1.03 \pm 0.05$ & $17.8 \pm 0.7$ & $64.9 \pm 1.4$ & $17.3 \pm 1.4$ & $0.037 \pm 0.001$ \\
    PointMaze rest, $k=40$      & $41.9 \pm 3.0$ & $1.29 \pm 0.02$ & $0.69 \pm 0.01$ & $0.0 \pm 0.0$  & $82.4 \pm 0.2$ & $17.6 \pm 0.2$ & $0.340 \pm 0.001$ \\
    PushT $100$\,px, $1.5$\,rad & $11.6 \pm 0.7$ & $1.46 \pm 0.01$ & $10.8 \pm 0.3$  & $0.0 \pm 0.0$  & $33.1 \pm 0.6$ & $66.9 \pm 0.6$ & $0.157 \pm 0.002$ \\
    \bottomrule
    \end{tabular}}
\end{table}

\subsubsection{SS-Grad with the same objective and budget as PALM}
\label{app:ssgrad-same-objective}
We use a nonzero action penalty for SS-Grad. Let us denote $J(\boldsymbol{u}) = \|f^{[T]}(z_0, \boldsymbol{u}) - z_g\|_2^2 + \frac{\alpha_u}{Td}\sum_{t=0}^{T-1}\|u_t\|_2^2$ the SS-Grad objective. We tuned $\alpha_u$ and kept the values that gave the best success rate.
We also ran SS-Grad with $\alpha_u=0$ and $4000$ Adam steps (same $\alpha_u$ and budget as PALM) and report success rates in Table~\ref{tab:ssgrad-same-objective}. Success rate drops by $5$ to $6$ points on all three tasks, so the gap with PALM on Wall and PointMaze does not come from the optimization budget or action penalty.
\begin{table}[h]
    \centering
    \small
    \caption{Success rate, final objective $J$ ($\alpha_u = 0$) and median gradient norm $\|\nabla_{\boldsymbol{u}} J\|$ ($\alpha_u = 0$), averaged over the sets of each task.}
    \label{tab:ssgrad-same-objective}
    \begin{tabular}{llccc}
    \toprule
    Task & Planner & SR (\%) $\uparrow$ & $J$ ($\times10^{-2}$) $\downarrow$ & $\|\nabla_{\boldsymbol{u}} J\|$ ($\times10^{-3}$) \\
    \midrule
    Wall      & SS-Grad ($\alpha_u = 0.01$)            & $72.2 \pm 0.5$ & $17.3 \pm 0.7$ & $2.94 \pm 0.06$ \\
              & SS-Grad ($\alpha_u = 0$, $4000$ steps) & $66.3 \pm 0.5$ & $11.9 \pm 0.4$ & $1.74 \pm 0.02$ \\
              & PALM                                   & $\mathbf{92.1 \pm 0.1}$ & $\mathbf{3.59 \pm 0.09}$ & $10.6 \pm 0.2$ \\
    \midrule
    PointMaze & SS-Grad ($\alpha_u = 0.1$)             & $42.4 \pm 0.8$ & $26.6 \pm 0.4$ & $28.2 \pm 0.4$ \\
              & SS-Grad ($\alpha_u = 0$, $4000$ steps) & $36.0 \pm 0.2$ & $27.3 \pm 0.5$ & $5.13 \pm 0.05$ \\
              & PALM                                   & $\mathbf{74.3 \pm 0.3}$ & $\mathbf{6.07 \pm 0.23}$ & $27.6 \pm 0.3$ \\
    \midrule
    PushT     & SS-Grad ($\alpha_u = 0.01$)            & $\mathbf{40.3 \pm 0.4}$ & $\mathbf{2.55 \pm 0.01}$ & $4.07 \pm 0.01$ \\
              & SS-Grad ($\alpha_u = 0$, $4000$ steps) & $35.1 \pm 0.2$ & $3.26 \pm 0.05$ & $2.28 \pm 0.02$ \\
              & PALM                                   & $37.6 \pm 0.3$ & $3.94 \pm 0.04$ & $22.3 \pm 0.5$ \\
    \bottomrule
    \end{tabular}
\end{table}
Table~\ref{tab:ssgrad-same-objective} also reports the final objective $J$ and the gradient norm $\|\nabla_{\boldsymbol{u}} J\|$ for both SS-Grad and PALM. With matched objective and budget, SS-Grad reaches gradient norms up to $6\times$ smaller than PALM on Wall and PointMaze, while its objective is up to $4.5\times$ higher, which indicates that SS-Grad reaches worse stationary points. PALM's gradient norm is not expected to vanish since PALM does not minimize $J$ directly but instead solves the constrained problem of Eq.~\ref{eq:ms_objective}, and stops once residuals reach the model accuracy.
On PushT, all planners reach similar performance (Section~\ref{sec:results-main}).

\newpage
\subsection{A case study: the inverted pendulum}
\label{app:pendulum}
We apply PALM to a pendulum swing-up with known dynamics to show how the shooting nodes and action rollouts evolve during optimization.

\paragraph{Problem.}
Given an initial state $(\theta_0, \dot\theta_0)$, we seek actions that bring the pendulum to the upright position $\theta=\pm \pi$ with zero velocity. To avoid the discontinuity of the angle, the state is $z_t = (\sin\theta_t, \cos\theta_t, \dot\theta_t)$, and the goal is $z_g = (0, -1, 0)$. The action is a scalar torque $u_t \in \mathbb{R}$. We solve
\begin{equation}
    \min_{\boldsymbol{u},\, \boldsymbol{z}} \;\sum_{t=0}^{T-1} \|u_t\|_2^2
    + \frac{\alpha_g}{2}\|f(z_{T-1}, u_{T-1}) - z_g\|_2^2
    \quad \text{s.t.} \quad z_{t+1} = f(z_t, u_t),\ t = 0, \ldots, T-2,
\end{equation}
with $T = 60$ steps ($3$\,s).

\paragraph{Dynamics.}
The dynamics $f$ are an Euler step with $\Delta t = 0.05\,\mathrm{s}$, $g = 9.8\,\mathrm{m/s^2}$ and rod length $L = 1\,\mathrm{m}$:
\begin{align}
    \dot\theta_{t+1} &= \dot\theta_t + \Delta t \left(-\frac{g}{L}\sin\theta_t + u_t\right), \\
    \sin\theta_{t+1} &= \sin\theta_t \cos(\Delta t\, \dot\theta_{t+1}) + \cos\theta_t \sin(\Delta t\, \dot\theta_{t+1}), \\
    \cos\theta_{t+1} &= \cos\theta_t \cos(\Delta t\, \dot\theta_{t+1}) - \sin\theta_t \sin(\Delta t\, \dot\theta_{t+1}).
\end{align}
The last two equations keep $(\sin\theta, \cos\theta)$ on the unit circle.

\paragraph{Initialization.}
Actions are initialized to zero. Shooting nodes are initialized by linear interpolation between $z_0$ and $z_g$, with Gaussian noise orthogonal to $z_g - z_0$, and their $(\sin\theta, \cos\theta)$ components are projected back to the unit circle.

\paragraph{Result.}
Figure~\ref{fig:pendulum} shows one solve, which illustrates how PALM works.
Because the dynamics constraints are relaxed early in the optimization, the shooting nodes can violate them and move freely in state space: by iteration $200$, they already form a swing-up trajectory that reaches the goal, while the rollout of the actions still oscillates around the start.
As the penalties and multipliers grow, the dynamics residual decreases and the rollout moves closer to the nodes (iterations $400$).
At iteration $500$, the rollout follows the nodes and reaches the goal: the trajectory found by relaxing the dynamics is now feasible. The same behavior appears on Wall (Figure~\ref{fig:wall_plan}).

\end{document}